\documentclass{article}

\pdfoutput=1
\PassOptionsToPackage{numbers,compress,sort}{natbib}

\usepackage[main,final,nonatbib]{neurips_2026}
\usepackage[utf8]{inputenc} % allow utf-8 input
\usepackage[T1]{fontenc}    % use 8-bit T1 fonts
\usepackage{url}            % simple URL typesetting
\usepackage{booktabs}       % professional-quality tables
\usepackage{amsfonts}       % blackboard math symbols
\usepackage{nicefrac}       % compact symbols for 1/2, etc.
\usepackage{microtype}      % microtypography
\usepackage[dvipsnames]{xcolor}
\usepackage{colortbl} % 
\usepackage{natbib}
\usepackage{amsmath}

\usepackage{graphicx}
\usepackage{xspace} 
\usepackage{subcaption} % 
\usepackage{enumitem} % 
\usepackage{wrapfig}
\usepackage{algorithm}
\usepackage{algpseudocode}
\usepackage{multirow}
\usepackage{arydshln}
\usepackage{bm}
\usepackage{bbm}
\usepackage{multirow}
\usepackage{mathtools}
\usepackage{amssymb} %\blacktriangleright
\usepackage{pifont}
\usepackage{tabularx}
\usepackage{array}
\definecolor{linkColor}{RGB}{237,4,140}
\definecolor{citecolor}{HTML}{0071bc}
\usepackage[
  pagebackref,
  colorlinks,
  linkcolor=linkColor,
  anchorcolor=linkColor,
  filecolor=linkColor,
  urlcolor=linkColor,
  citecolor=citecolor,
  bookmarksopen=true,
  bookmarksnumbered=true,
  bookmarksopenlevel=3,
  bookmarksdepth=3,
]{hyperref} 
\usepackage{pgfplots}
\usepackage[capitalize]{cleveref}
\crefname{section}{Sec.}{Secs.}
\Crefname{section}{Section}{Sections}
\Crefname{table}{Table}{Tables}
\crefname{table}{Table}{Tables}
\Crefname{figure}{Figure}{Figures}
\crefname{figure}{Figure}{Figures}
\Crefname{theorem}{Theorem}{Theorems}
\crefname{theorem}{Thm.}{Thm.s}
\Crefname{algorithm}{Algorithm}{Algorithms}
\crefname{algorithm}{Algo.}{Algos.}
\crefname{appendix}{App.}{Apps.}      % 
\Crefname{appendix}{Appendix}{Appendices} % 

\definecolor{darkgreen}{rgb}{0.0,0.5,0.0}

\definecolor{NiceViolet}{RGB}{156,45,177}
\definecolor{NiceGray}{HTML}{696969}
\definecolor{NiceGreen}{RGB}{73,168,100}

\newcommand{\positive}[1]{\textcolor{Green}{+ #1}}
\newcommand{\negative}[1]{\textcolor{red}{- #1}}
\newcommand{\cmark}{\ding{51}}%
\newcommand{\xmark}{\ding{55}}%

\newcommand{\eg}{\emph{e.g.}}

\newcommand{\std}[1]{~$_{\pm{\text{#1}}}$}

\newcommand{\pgraph}[1]{\noindent \textbf{#1.\,}}

\newcommand{\Ours}{\textsc{Explore}\xspace}

\newcommand{\Ourvla}{{Explore}VLA\xspace}
\title{\textit{Never Stop Learning}: Test-Time Reinforcement Learning for Vision-Language-Action Models}

\author{%
  Xinying Yi \quad
  Jingjing Jiang \quad
  Chao Ma\thanks{Corresponding author.} \\
  MoE Key Lab of Artificial Intelligence, Institute of AI \\
  Shanghai Jiao Tong University, Shanghai, China \\
  \texttt{xyyi0623@sjtu.edu.cn} \quad
  \texttt{jingjingjiang2017@gmail.com} \\
  \texttt{chaoma@sjtu.edu.cn} \\[0.5em]
  \small Project Page: \url{https://swilder7.github.io/explore-vla}
}

\begin{document}

\maketitle

\begin{abstract}
Test-time compute scaling offers a promising path for improving foundation models beyond training-time data and parameters.
For Vision-Language-Action (VLA) models, however, applying this paradigm through online reinforcement learning remains challenging due to two coupled limitations.
Candidate chunks are often biased toward the pretrained policy's high-likelihood regions, while sparse outcome-level feedback lacks process grounding, making reward signals weakly discriminative and exploration insufficiently guided.
To address these challenges, we propose \textbf{\Ours}, a simulator-based test-time reinforcement learning framework that coordinates \textbf{Explo}itation and \textbf{Explo}ration for action-chunk generation and drives policy optimization with physics-grounded process \textbf{re}wards.
Through this joint design, \Ours broadens the effective action space while preserving the pretrained prior and derives faithful process rewards from dense physical interaction feedback to guide online policy improvement.
Experiments on SimplerEnv-WidowX, DexMG, and RoboCasa validate the effectiveness of \Ours, with consistent improvements across autoregressive and diffusion-based VLA backbones.
\end{abstract}

\section{Introduction}
\label{sec:intro}

Scaling test-time compute~\citep{snell2024scaling,brown2024large,wu2024inference,zhu2025internvl3,jiang2025corvid,kwok2025robomonkey,yang2025steering} has recently emerged as a complementary dimension of capability scaling for large foundation models, beyond training-time data and parameters. 
This regime relies on tractable scoring signals over candidate outputs that can be evaluated without physical interaction with the environment, such as rule-based verifiers~\citep{chen2021codex,li2022alphacode} and learned reward models~\citep{lightman2024verify,cobbe2021gsm8k}. 
However, such signals remain unavailable for Vision-Language-Action (VLA) models in robotic manipulation~\citep{brohan2022rt,zitkovich2023rt,o2024open,driess2023palm,wu2023unleashing,cheang2024gr,qu2025spatialvla}, with policies pretrained from demonstration data and verifiable feedback arising only from environment execution. 
This constrains test-time scaling for VLAs in two coupled ways tied to the pretrained policy distribution and the structure of execution feedback. 
Reinforcement learning (RL)~\citep{sutton2018reinforcement} offers a natural paradigm of test-time scaling for VLAs through online adaptation from execution feedback~\citep{liu2026ttvla,bai2025evolvevla,zang2026ttpl}, yet realizing it on leading foundation VLAs leaves these two coupled challenges without a joint solution. 

In this paper, we focus on two coupled structural challenges. 
\textbf{\emph{(i)} Action-distribution narrowness.} A pretrained VLA concentrates its actions within a narrow high-likelihood region shaped by demonstration data. Consequently, on-policy sampling produces near-duplicate candidates whose rewards offer no informative gradient signal for policy updates, while naively broadening the sampling distribution erodes the pretrained prior that test-time RL is intended to refine. 
\textbf{\emph{(ii)} Reward sparsity and weak grounding.} A complete task execution returns only a binary outcome at episode end. Such sparse outcomes (\eg, the delayed feedback~\citep{zang2026ttpl}) preclude per-step credit assignment over long-horizon trajectories. While learned process critics have been introduced to provide denser process rewards~\citep{liu2026ttvla,bai2025evolvevla}, they tend to drift on out-of-distribution rollouts and yield rewards weakly calibrated to physical task progress. 
These two challenges are deeply coupled, as broadened exploration without process-grounded rewards reduces to random perturbation, whereas faithful rewards without diverse candidates collapse to uninformative gradients. 
Addressing them therefore requires a joint design that simultaneously expands the candidate distribution under controlled deviation from the pretrained prior and supplies dense, physics-grounded process supervision.

We propose \textbf{\Ours}, a simulator-based test-time reinforcement learning framework that addresses both challenges within a per-decision-step optimization loop. 
To resolve action-distribution narrowness, \Ours employs \textit{coordinated exploration-exploitation action-chunk generation}, constructing at each decision step a candidate group that combines high-confidence action chunks drawn from the current policy with exploratory chunks from a deliberately broadened distribution. This design effectively expands the action space without abandoning the pretrained prior. 
To address reward sparsity and weak grounding, \Ours performs \textit{physics-grounded process reward modeling}, rolling out each candidate from a shared cached simulator state and accumulating step-wise rewards from simulated physical feedback into a comparable, progress-aligned chunk-level score. 
Subsequently, \Ours restores the simulator to the cached state, appends the highest-scoring action chunk to the executed trajectory, and updates the policy from the reward-scored candidate group via an architecture-adaptive GRPO applicable to both autoregressive and diffusion-based VLA architectures. 

We evaluate \Ours on three benchmarks, including SimplerEnv-WidowX~\citep{li2024evaluating}, DexMG~\citep{jiang2025dexmimicgen}, and RoboCasa~\citep{nasiriany2024robocasa}, and observe consistent improvements across two typical VLA architectures, namely the autoregressive-based UniVLA~\citep{wang2025unified} and the diffusion-based ACG~\citep{park2026acg}. 
Notably, \Ours raises UniVLA on SimplerEnv-WidowX from 69.8\% to 81.3\% (\textbf{+11.5} absolute) and boosts ACG on DexMG from 36.27\% to 46.19\% (\textbf{+9.92}), demonstrating the effectiveness of the proposed framework and establishing the practical value of test-time RL for VLA models.

Our contributions are summarized as follows:
\begin{itemize}[topsep=0pt,itemsep=0pt]
\item We propose \Ours, a simulator-based test-time reinforcement learning framework that performs per-decision-step policy improvement from dense interaction feedback, enabling VLA models to adapt to complex robotic manipulation. 

\item We develop \textit{coordinated exploration-exploitation action-chunk generation}, which constructs complementary exploitation and exploration candidates to preserve the pretrained policy prior while broadening the effective action space.  
\item We introduce \textit{physics-grounded process reward modeling}, which evaluates candidate action chunks via dense feedback from simulator interaction, providing faithful process-level rewards for VLA test-time reinforcement learning. 
\end{itemize}
\section{Related Work}
\label{sec:rw}

\pgraph{Vision-Language-Action Models} 
VLA models can be broadly organized by their training and adaptation stages. 
\textit{Vanilla VLA models} learn general-purpose robot policies from broad robot, web, video, or multimodal data, spanning large-scale robot transformers~\cite{brohan2022rt,zitkovich2023rt,o2024open}, open generalist policies~\cite{octo_2023,kim2024openvla,li2024towards}, spatial and world-model-based policies~\cite{driess2023palm,wu2023unleashing,cheang2024gr,qu2025spatialvla,zhen20243dvla,li2024cogact}, and diffusion-based action models~\cite{black2024pi_0,intelligence2025pi_,bjorck2025gr00t,liu2024rdt,shukor2025smolvla,wen2025lladavla,yang2025magma,liu2025hybridvla}.
\textit{Post-trained VLA models} further specialize these policies through task-specific fine-tuning~\cite{kim2025fine,zheng2024tracevla,lin2025onetwovla}, world-dynamics post-training~\cite{wang2025unified,jang2025dreamgen,kim2026pri4r}, spatial robustness training~\cite{chen2025internvla,yuan2025depthvla,zhang2025dig}, temporal memory modeling~\cite{jang2025contextvla,shi2025memoryvla,wang2025lola}, embodiment-aware adaptation~\cite{cai2026xiaomi,ding2025humanoid}, and reinforcement-learning alignment~\cite{huang2025co,zhang2025reinbot,chen2025tgrpo,ye2025vla,li2025simplevla,lu2025vla,chen2025rlrc}.
These training-stage advances have greatly improved VLA policies before deployment, while a complementary family of \textit{test-time adapted VLA models} seeks to further improve inference through additional computation or online feedback.
Existing methods either allocate additional test-time computation without updating the base policy~\cite{ma2025blurr,park2026acg,jang2025mgselect,kwok2025robomonkey,wu2025seal}, or adapt the policy from test-time feedback~\cite{bai2025evolvevla,liu2026ttvla,zang2026ttpl}.
For example, EVOLVE-VLA~\cite{bai2025evolvevla} uses a learned progress estimator for environment-feedback adaptation, TT-VLA~\cite{liu2026ttvla} performs on-the-fly adaptation with step-wise task-progress rewards, and PDF~\cite{zang2026ttpl} learns a lightweight perturbation module from delayed feedback.
\Ours instead performs architecture-adaptive test-time reinforcement learning over VLA action chunks.
It coordinates exploitation and exploration to construct reward-discriminative candidate groups, evaluates them with physics-grounded process rewards, and turns process-level feedback into online policy updates.

\pgraph{Test-Time Learning}
Test-time learning can be broadly divided into test-time scaling without parameter updates and test-time training with online updates.
Test-time scaling improves inference by allocating extra computation to sampling and search~\cite{wang2022self,zhou2023language,xie2024monte,snell2024scaling}, reward-guided decoding or verification~\cite{deng2023reward,zhang2025openprm}, and parameter-free prediction adjustment under distribution shift~\cite{li2016adabn,iwasawa2021t3a,boudiaf2022parameter,karmanov2024efficient,hu2024bafta}.
In contrast, test-time training adapts model parameters or lightweight modules during inference.
For example, TTT~\cite{sun2020ttt} optimizes a self-supervised objective on unlabeled test samples, while Tent~\cite{wang2020tent} performs online adaptation by minimizing prediction entropy.
This paradigm has also been extended to vision-language and reasoning settings~\cite{niu2022eata,sun2024learning,behrouz2024titans,ma2023swapprompt,hardt2023test,akyurek2024surprising,dalal2025one,wang2025test}.
For VLA models, test-time learning has only recently been explored through environment-feedback adaptation and perturbation learning~\cite{bai2025evolvevla,liu2026ttvla,zang2026ttpl}.
Different from methods that mainly adjust predictions, prompts, representations, or auxiliary modules, \Ours optimizes action-level behavior through coordinated candidate action chunks.
Its update signal comes from physics-grounded process rewards, rather than prediction confidence or self-supervised consistency alone.
\begin{figure}[!tbp]
\centering
\includegraphics[
width=1.0\linewidth,
trim=0cm 6.7cm 6.5cm 5.5cm,
clip
]{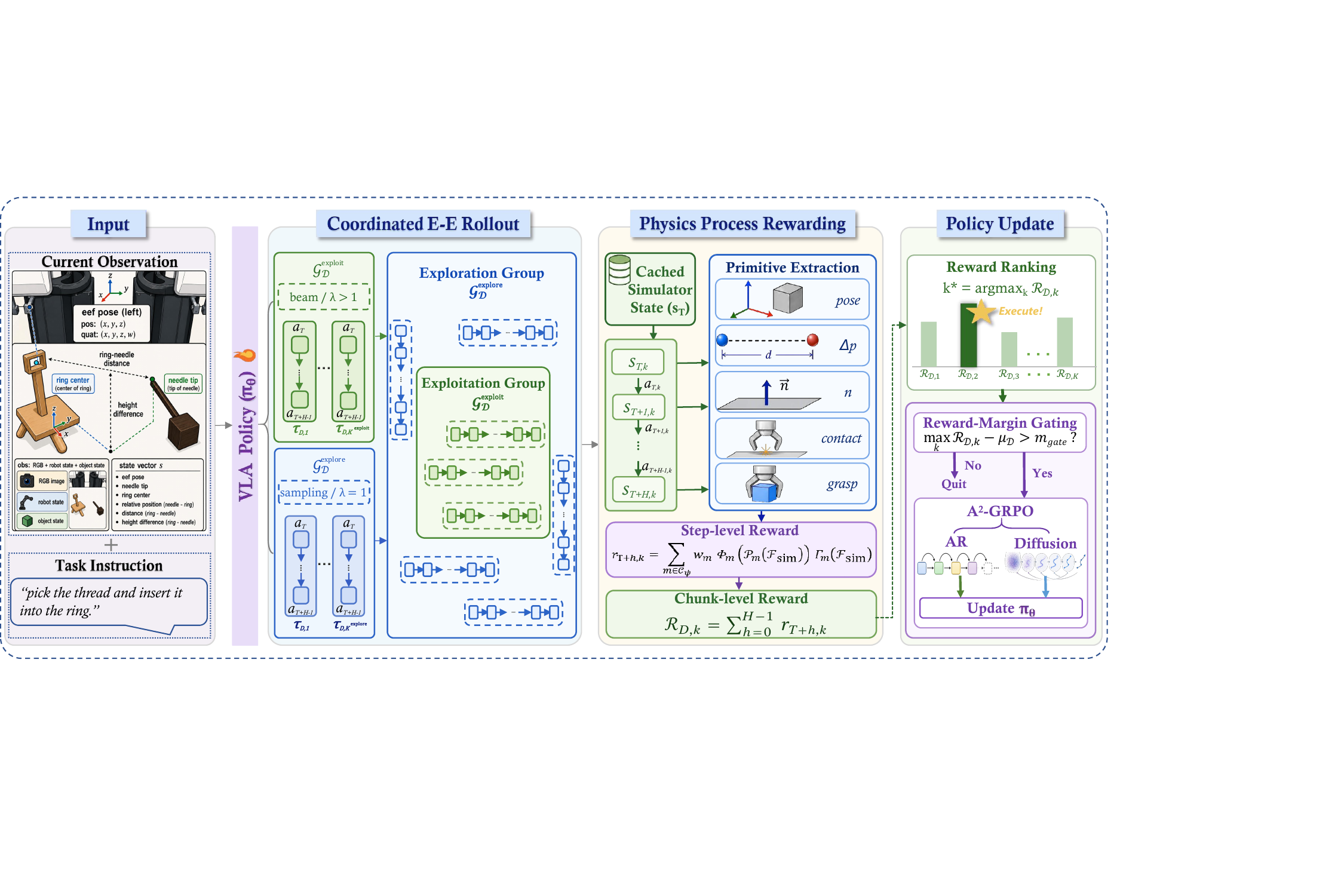}
\vspace{-5mm}
\caption{
\textbf{Method overview.}
\Ours is a test-time reinforcement learning framework for VLA models. It coordinates exploitation and exploration to generate diverse candidate action chunks, evaluates them with physics-grounded process rewards, executes the highest-scoring chunk, and updates the policy online with an architecture-adaptive GRPO (A$^2$-GRPO).
}
\label{fig:method_overview}
\vspace{-4mm}
\end{figure}

\section{Methodology}
\label{sec:method}

\pgraph{Problem Formulation}
Robotic manipulation under language instructions is commonly formulated as a partially observable Markov decision process (POMDP), 
\begin{equation}
\mathcal{M}=(\mathcal{S},\mathcal{A},\mathcal{O},\mathcal{L}),
\end{equation}
where $\mathcal{S}$ denotes the latent state space of the environment, $\mathcal{A}$ is the action space, $\mathcal{O}$ is the observation space, and $\mathcal{L}$ represents the space of task instructions. Given an instruction $l\in\mathcal{L}$, \textbf{at the $\mathcal{D}$-th decision step}, the VLA policy $\pi_{\boldsymbol{\theta}}$ receives a corresponding observation $o_{\mathcal{D}}\in\mathcal{O}$ and generates a short-horizon action chunk $\tau_\mathcal{D} = (a_T, a_{T+1}, \cdots, a_{T+H-1})$,  
\begin{equation}
\tau_\mathcal{D}
\sim
\pi_{\boldsymbol{\theta}}(\cdot \mid o_\mathcal{D},l),
\end{equation}
where each decision step starts at the action index $T=\mathcal{D}H$, with $H$ denoting the chunk horizon. 

\pgraph{Method Overview}
As illustrated in \cref{fig:method_overview}, we propose a test-time reinforcement learning framework (\Ours), enabling VLA models to self-improve continuously at test time. At each decision step, the proposed \Ours first coordinates exploitation and exploration to generate a diverse candidate group of action chunks (\cref{sec:generation}), which are then evaluated with a physics-grounded process reward that converts dense environment feedback into chunk-level scores (\cref{sec:reward}), and finally integrates an architecture-adaptive group relative policy optimization (A$^2$-GRPO) to turn the group rewards into an in-place policy update (\cref{sec:s2_training}). 

\subsection{Coordinated Exploration-Exploitation Action-Chunk Generation}
\label{sec:generation}

To mitigate test-time distribution shift, we coordinate exploration and exploitation to broaden the coverage of the effective action space beyond baseline VLAs' high-confidence inference distribution. Specifically, at each decision step $\mathcal{D}$, we construct two complementary groups of candidate actions: an exploitation group $\mathcal{G}^{\text{exploit}}_{\mathcal{D}}$ and an exploration group $\mathcal{G}^{\text{explore}}_{\mathcal{D}}$, 
\begin{equation}
\label{eq:two-groups}
\begin{aligned}
\mathcal{G}^{\text{exploit}}_{\mathcal{D}} 
&= \bigl\{\,\tau_{\mathcal{D},i}\,\bigr\}_{i=1}^{K^{\text{exploit}}},
& \tau_{\mathcal{D},i} &{\sim} \pi_{\boldsymbol{\theta}}(\,\cdot\mid o_{\mathcal{D}}, l\,), \\[2pt]
\mathcal{G}^{\text{explore}}_{\mathcal{D}} 
&= \bigl\{\,\tau_{\mathcal{D},j}\,\bigr\}_{j=1}^{K^{\text{explore}}},
& \tau_{\mathcal{D},j} &{\sim} \tilde{\pi}_{\boldsymbol{\theta}}(\,\cdot\mid o_{\mathcal{D}}, l\,),
\end{aligned}
\end{equation}
where $\pi_{\boldsymbol{\theta}}$ denotes the high-confidence action distribution of the baseline VLA, and $\tilde{\pi}_{\boldsymbol{\theta}}$ denotes its broadened variant covering the full action distribution (\eg, via temperature scaling).
Let $T \coloneqq \mathcal{D}H$ denote the starting action index, where $H$ is the horizon of an action chunk.
The current policy $\pi_{\boldsymbol{\theta}}$ constructs a candidate group $\mathcal{G}_{\mathcal{D}}=\{\tau_{\mathcal{D},k}\}_{k=1}^{K}$ conditioned on the corresponding observation $o_\mathcal{D}$ and instruction $l$, where $K=K^{\text{exploit}}+K^{\text{explore}}$ with $K^{\text{exploit}}, K^{\text{explore}} \in \mathbb{N}_{>0}$. Each candidate $\tau_{\mathcal{D},k}$ is generated by $\pi_{\boldsymbol{\theta}}$ under a control variable $\xi_k$, whose admissible space depends on the action-head architecture: 
\begin{equation}
\tau_{\mathcal{D},k}
=
\operatorname{Gen}\!\left(
\pi_{\boldsymbol{\theta}},\,
o_{\mathcal{D}},\,
l;\,
\xi_k
\right),
\quad
\xi_k \in
\begin{cases}
\Xi^{\text{exploit}}, & \text{if } k \le K^{\text{exploit}},\\[2pt]
\Xi^{\text{explore}}, & \text{otherwise},
\end{cases}
\end{equation}
and the resulting $\tau_{\mathcal{D},k}$ is assigned to $\mathcal{G}^{\text{exploit}}_{\mathcal{D}}$ or $\mathcal{G}^{\text{explore}}_{\mathcal{D}}$ accordingly. For autoregressive VLA heads, sampling $\xi_k$ from $\Xi^{\text{exploit}}$ corresponds to beam search or beam sampling that favors \textit{high-likelihood action chunks}, while sampling from $\Xi^{\text{explore}}$ corresponds to ancestral sampling that yields \textit{diverse rollouts}. Analogously, for diffusion-based action heads, $\xi_k$ is instantiated as the classifier-free guidance scale $\lambda_k$, with $\Xi^{\text{exploit}}=\{\lambda_k:\lambda_k>1\}$ and $\Xi^{\text{explore}}=\{1\}$.

These candidate action chunks $\{\tau_{\mathcal{D},k}\}_{k=1}^{K}$ are then scored by the proposed physics-grounded process reward in \cref{eq:reward_fun}. We select the highest-scoring action chunk $\tau_{\mathcal{D}}^{\star}$ for execution over $[T, T+H-1]$, and reuse the full candidate group with its rewards as process-level supervision for the subsequent policy update.
In summary, the coordinated exploitation-exploration design preserves the pretrained policy prior while broadening the coverage and enhancing the diversity of the action space. 

\subsection{Physics-Grounded Process Reward Modeling}

\label{sec:reward}
To address the sparsity of outcome rewards (\eg, success or failure) and the limited physical grounding of learned reward models, we propose \textit{physics-grounded process reward modeling}, which leverages dense interaction feedback, including object poses, contact relations, grasp states, and task-relevant kinematic constraints, obtained by rolling out candidate trajectories in a physics simulator. The resulting reward preserves meaningful variation across candidate action chunks, yielding more faithful feedback on robotic manipulation progress for group-based policy optimization in \cref{sec:s2_training}. 

\pgraph{Process Reward Formulation} 
We introduce a \textit{state-caching and environment-restoration mechanism} within the simulator to ensure that all candidate action chunks are evaluated from the same initial state. Formally, for the decision step $\mathcal{D}$ with starting action index $T=\mathcal{D}H$, we evaluate each candidate action chunk $\tau_{\mathcal{D},k} = (a_{T, k}, a_{T+1, k}, \cdots, a_{T+H-1, k})$ by rolling it out from the cached simulator state $s_T$. For candidate-indexed notation, we write this shared initial state as $s_{T,k}$ for the $k$-th rollout. The subsequent candidate-specific states evolve as follows:
\begin{equation}
s_{T+h+1,k}
=
\mathcal{F}_{\text{sim}}\!\left(
s_{T+h,k}, a_{T+h,k}
\right),
\quad
h=0, 1, \ldots,H-1,
\end{equation}
where $\mathcal{F}_{\text{sim}}$ is the simulator transition function, and $s_{T+h,k}$ denotes the simulator state of the $k$-th candidate at the action step $T+h$. 
Instead of learning a separate critic, we define each step reward $r_{\psi}$ analytically as a weighted composition of physics-aware physical primitives:
\begin{equation}
\small
r_{\psi}\!\left(
s_{T+h,k}, a_{T+h,k}
\right)
=
\sum_{m \in \mathcal{C}_{\psi}}
w_m \,
\Phi_m\!\Big(
\mathcal{P}_m\!\left(
\mathcal{F}_{\text{sim}}\!\left(
s_{T+h,k}, a_{T+h,k}
\right)
\right)
\Big)\,
\Gamma_m\!\left(
\mathcal{F}_{\text{sim}}\!\left(
s_{T+h,k}, a_{T+h,k}
\right)
\right),
\end{equation}
where $\mathcal{C}_{\psi}$ denotes the set of active reward terms for task configuration $\psi$, $m$ indexes one such term, and $w_m$ is its scalar weight.
$\mathcal{P}_m$ extracts physics-aware observables from the post-transition simulator state $s_{T+h+1,k}$, $\Phi_m$ maps them to smooth reward values, and $\Gamma_m\in\{0,1\}$ activates the term only when its physical preconditions are satisfied. 
Under task-specific reward configuration $\psi$, the chunk-level process reward accumulates step-wise rewards over the short-horizon ($H$) rollout:
\begin{equation}
\label{eq:reward_fun}
\mathcal{R}_{\mathcal{D},k}
=
\sum_{h=0}^{H-1}
r_{\psi}\!\left(
s_{T+h,k}, a_{T+h,k}
\right),
\quad
k=1, 2, \ldots, K.
\end{equation}

\pgraph{Physical Interaction Primitives}
The observables extracted by $\mathcal{P}_m$ summarize task-relevant physical states and interaction patterns, including object pose, contact relations, grasp status, and relative spatial relations.
In practice, $\Phi_m$ is instantiated with a compact set of smooth potential functions, including exponential distance decay, sigmoid proximity bonuses, and axis-projected progress terms:
\begin{equation}
\Phi_m \in
\left\{
\exp(-\alpha \|\Delta \mathbf{p}\|),\;
\sigma(-\alpha d),\;
\max(0, \Delta \mathbf{p}^{\top}\mathbf{n})
\right\},
\end{equation}
where $\Delta \mathbf{p}$ denotes relative displacement, $d$ denotes signed geometric distance, $\mathbf{n}$ is a task-specific normal or motion axis, $\alpha$ is a positive scaling coefficient, and $\sigma(\cdot)$ denotes the sigmoid function.

\begin{algorithm}[t]
\caption{A$^2$-GRPO Update at Decision Step $\mathcal{D}$}
\label{alg:A$^2$-GRPO}
\begin{algorithmic}[1]
\Require \parbox[t]{\dimexpr\linewidth-\labelwidth}{
  Policy $\pi_{\boldsymbol{\theta}_{\mathcal{D}}}$, action chunks $\mathcal{G}_{\mathcal{D}}=\{\tau_{\mathcal{D},k}\}_{k=1}^{K}$, rewards $\{\mathcal{R}_{\mathcal{D},k}\}_{k=1}^{K}$, 
  hyperparameters $m_\text{gate}$
  % hyperparameters $\tau$
}

\State $\mu_{\mathcal{D}}\gets \frac{1}{K}\sum_{k=1}^{K}\mathcal{R}_{\mathcal{D},k},\quad
\sigma_{\mathcal{D}}\gets \sqrt{\frac{1}{K}\sum_{k=1}^{K}(\mathcal{R}_{\mathcal{D},k}-\mu_{\mathcal{D}})^2}$

\State $k^{\star}\gets \arg\max_k \mathcal{R}_{\mathcal{D},k}$,\quad $\tau_{\mathcal{D}}^{\star}\gets \tau_{\mathcal{D},k^{\star}}$

\If{$\mathcal{R}_{\mathcal{D}, k^{\star}}-\mu_{\mathcal{D}}\le m_\text{gate}$}
\Comment{{Reward-margin gating using} \cref{eq:gating}}
    \State $\boldsymbol{\theta}_{\mathcal{D}+1} \gets  \boldsymbol{\theta}_{\mathcal{D}}$
    % \State \Return $\boldsymbol{\theta}_{\mathcal{D}},\ \tau_{\mathcal{D}}^{\star}$

\Else
\State $\hat{A}_{\mathcal{D},k}\gets
(\mathcal{R}_{\mathcal{D},k}-\mu_{\mathcal{D}}) / (\sigma_{\mathcal{D}}+\epsilon_{\mathrm{adv}})$,
$\; k=1, 2, \ldots, K$

\State Compute $\{\ell^{\mathrm{head}}_{\mathcal{D},k}(\boldsymbol{\theta})\}_{k=1}^{K}$ for $\{\tau_{\mathcal{D},k}\}_{k=1}^{K}$
\Comment{Instantiate head term with \cref{eq:init_ldk}}

\State Set head regularizer $\Omega^{\mathrm{head}}_{\mathcal{D}}$

\State $\mathcal{L}_{\text{A$^2$-GRPO},\mathcal{D}}\gets
\dfrac{1}{K}\sum_{k=1}^{K}
\ell^{\mathrm{head}}_{\mathcal{D},k}(\boldsymbol{\theta})
+
\Omega^{\mathrm{head}}_{\mathcal{D}}$

\State $\boldsymbol{\theta}_{\mathcal{D}+1} \gets
\boldsymbol{\theta}_{\mathcal{D}}
-\eta\cdot
\mathrm{ClipGrad}
\left(
\nabla_{\boldsymbol{\theta}}\mathcal{L}_{\text{A$^2$-GRPO}, \mathcal{D}}, \; \delta_{\max}
\right)$
\EndIf

\State \Return $\boldsymbol{\theta}_{\mathcal{D}+1},\ \tau_{\mathcal{D}}^{\star}$
\end{algorithmic}
\vspace{-1mm}
\end{algorithm}

% \subsection{Test-Time Training Pipeline}
\subsection{Test-Time Policy Optimization with Architecture-Adaptive GRPO}
\label{sec:s2_training}

As summarized in \cref{alg:A$^2$-GRPO}, \Ours performs test-time adaptation through an iterative per-decision-step optimization loop. 
At the $\mathcal{D}$-th decision step, it takes the candidate action chunks $\{\tau_{\mathcal{D},k}\}_{k=1}^{K}$ obtained in~\cref{sec:generation} and the rewards $\{\mathcal{R}_{\mathcal{D},k}\}_{k=1}^{K}$ yielded by the physics-grounded process reward in \cref{sec:reward}, and updates the current policy $\pi_{\boldsymbol{\theta}_{\mathcal{D}}}$ online via an architecture-adaptive GRPO. The algorithm finally returns both the updated parameters $\boldsymbol{\theta}_{\mathcal{D}+1}$ and the selected chunk $\tau_{\mathcal{D}}^{\star}$. 
We next detail test-time policy optimization with our architecture-adaptive GRPO. 

\pgraph{Reward-Margin Gating} 
\textit{For memory-efficient adaptation under the expanded action space}, we strategically adopt lightweight GRPO-style updates in the native output space of each VLA action head. Given the physics-grounded rewards $\{\mathcal{R}_{\mathcal{D},k}\}_{k=1}^{K}$ within a group, a critic-free, group-relative advantage $\hat{A}_{\mathcal{D},k}$ is obtained by normalizing each reward against the group mean $\mu_{\mathcal{D}}$ and standard deviation $\sigma_{\mathcal{D}}$~\citep{shao2024deepseekmath}. 
However, such normalization is scale-invariant. When all candidates in a group attain similarly low rewards, $\hat{A}_{\mathcal{D},k}$ is still pushed toward $\pm 1$, injecting noisy gradients that destabilize test-time optimization. 
We therefore introduce \textit{Reward-Margin Gating}, which admits an update only when the best-in-group reward clears a margin $m_\text{gate}$ above the mean:
\begin{equation}
\label{eq:gating}
g_{\mathcal{D}}
\;\triangleq\;
\mathbb{1}\!\left[\,\max_{k}\mathcal{R}_{\mathcal{D},k} \;-\; \mu_{\mathcal{D}} \;>\; m_\text{gate}\,\right].
\end{equation}
The policy is updated only when $g_{\mathcal{D}}=1$ and silently held fixed otherwise. 

\pgraph{Architecture-Adaptive Group Relative Policy Optimization (A$^2$-GRPO)}
The test-time group objective shares a common form across action decoding heads,
\begin{equation}
\mathcal{L}_{\text{A$^2$-GRPO},\mathcal{D}}
=
\frac{1}{K}
\sum_{k=1}^{K}
\ell^{\mathrm{head}}_{\mathcal{D},k}(\boldsymbol{\theta})
+
\Omega^{\mathrm{head}}_{\mathcal{D}},
\end{equation}
where $\ell^{\mathrm{head}}_{\mathcal{D},k}$ is a head-native term that realizes the advantage-weighted policy update for the $k$-th action chunk, and $\Omega^{\mathrm{head}}_{\mathcal{D}}$ is a head-specific regularizer. Specifically, $\ell^{\mathrm{head}}_{\mathcal{D},k}$ is given by 
\begin{equation}
\label{eq:init_ldk}
\ell^{\mathrm{head}}_{\mathcal{D},k}(\boldsymbol{\theta})
=
\begin{cases}
-\operatorname{sg}\!\left(\hat{A}_{\mathcal{D},k}\right)
\displaystyle
\sum_{u=1}^{L_k}
\log
\pi_{\boldsymbol{\theta}}
\left(
z_{k,u}
\mid
o_{\mathcal{D}},l,z_{k,<u}
\right),
& \text{autoregressive head},\\[4mm]
-\min\!\left(
\rho_{\mathcal{D},k}\hat{A}_{\mathcal{D},k}, \; 
\bar{\rho}_{\mathcal{D},k}\hat{A}_{\mathcal{D},k}
\right),
& \text{diffusion head},
\end{cases}
\end{equation}
where $z_{k,u}$ denotes the $u$-th generated action token of $\tau_{\mathcal{D},k}$ with sequence length $L_k$, and the loss-space ratio $\rho_{\mathcal{D},k}$ together with its clipped counterpart $\bar{\rho}_{\mathcal{D},k}$ will be specified below. 

\textit{In the autoregressive case}, the log-likelihood is summed only over the valid action-token vocabulary. We set $\Omega^{\mathrm{head}}_{\mathcal{D}}=0$, since each decision step performs a single on-policy gradient step that obviates importance-ratio clipping. 
\textit{In the diffusion case}, we instead construct a GRPO-clipped surrogate in loss space due to the lack of an explicit per-token likelihood. We replay the cached sampling path from the stored initial noise and conditioning features, recompute the native velocity-matching loss $\mathcal{L}_{\mathrm{vel},\mathcal{D},k}(\boldsymbol{\theta})$, and define the loss-space ratio as
\begin{equation}
\rho_{\mathcal{D},k}
=
\exp\!\left(
-\mathcal{L}_{\mathrm{vel},\mathcal{D},k}(\boldsymbol{\theta})
+
\operatorname{sg}\!\left(
\mathcal{L}_{\mathrm{vel},\mathcal{D},k}(\boldsymbol{\theta})
\right)
\right).
\end{equation} 
This surrogate satisfies $\rho_{\mathcal{D},k}\equiv 1$ in value while $\nabla_{\boldsymbol{\theta}}\rho_{\mathcal{D},k}=-\nabla_{\boldsymbol{\theta}}\mathcal{L}_{\mathrm{vel},\mathcal{D},k}$, mimicking the importance ratio in loss space. 
The clipped counterpart $\bar{\rho}_{\mathcal{D},k}$ restricts $\rho_{\mathcal{D},k}$ to the interval $[1-\epsilon,1+\epsilon]$, and the regularizer is $\Omega^{\mathrm{head}}_{\mathcal{D}}=-\beta\mathcal{H}_{\mathrm{nat},\mathcal{D}}$, where $\mathcal{H}_{\mathrm{nat},\mathcal{D}}$ is the entropy of the predicted velocity distribution at the cached sampling step and $\beta>0$.

After computing $\mathcal{L}_{\text{A$^2$-GRPO},\mathcal{D}}$, \Ours updates the trainable parameters with a single optimization step using step size $\eta$ and gradient-norm clipping threshold $\delta_{\max}$, and the policy is then returned to evaluation mode to continue the rollout. 
Owing to this in-loop conversion of physical feedback into a step-wise policy improvement signal, the proposed \Ours achieves self-improvement entirely at test time, without offline supervised fine-tuning, external critics, or reference-policy caching. 
\begin{table}[!t]
\centering
\footnotesize
\caption{\textbf{Comparison of test-time adaptation strategies} across action selection criteria, VLA update (Upd), RL-based optimization (RL), average SR (\%), and inference time (h). 
}
\label{tab:tta_strategy_comparison}
\setlength{\tabcolsep}{2.7pt}
\begin{tabularx}{\textwidth}{l >{\centering\arraybackslash}p{4.7cm} cccccc}
\toprule

\multirow{2}{*}{\textbf{Methods}}
&\multirow{2}{*}{\textbf{Action Selection Criterion}}
&\multirow{2}{*}{\textbf{Upd}}
&\multirow{2}{*}{\textbf{RL}}
&\multicolumn{2}{c}{\multirow{1}{*}{\textbf{DexMG}}} 
&\multicolumn{2}{c}{\multirow{1}{*}{\textbf{SimplerEnv}}}  
\\

& & &
&{Average SR} &{Time} 
&{Average SR} &{Time} 
\\ 

\midrule
\rowcolor[gray]{0.9}
Baseline &-- 
&-- &-- 
&36.27 \qquad\quad\,  &\,\, 2.01 
&69.79 \qquad\quad\, & 1.59
\\

Best-of-\(N\) & physics-grounded score
&\xmark  &\xmark 
&42.44 (\positive{6.17}) &14.04 
&72.92 (\positive{3.13}) &4.43
\\

LAME-style~\cite{boudiaf2022parameter} &the conditional entropy of prediction
&\xmark &\xmark 
& 37.96 (\positive{1.69}) &32.74 
& 66.67 (\negative{3.12}) & 6.93
\\

Tent-style~\cite{wang2020tent} &the probability entropy of prediction 
&\cmark &\xmark 
& 37.96 (\positive{1.69}) &\,\, 4.49 
& 67.71 (\negative{2.08}) & 1.74
\\

\rowcolor{NiceViolet!15}
\textbf{\Ours} 
&\textbf{our physics-grounded process reward} 
&\cmark &\cmark 
&\, \textbf{46.19 (\positive{9.92})} &16.84 
&\; \textbf{81.25 (\positive{11.46})} & 7.61
\\
\bottomrule
\end{tabularx}
\vskip -0.1in
\end{table}

\section{Experiments}
\label{sec:exp}

\pgraph{Benchmarks}
Following the official evaluation protocols of UniVLA~\cite{wang2025unified} and ACG~\cite{park2026acg}, we evaluate \Ours on three standard VLA benchmarks. 
\textbf{SimplerEnv-WidowX}~\cite{li2024evaluating} assesses VLA generalization under variations in lighting, textures, and viewpoints on 4 representative tasks: \textit{Put Spoon on Towel}, \textit{Put Carrot on Plate}, \textit{Stack Block}, and \textit{Put Eggplant in Basket}. 
DexMimicGen (\textbf{DexMG})~\cite{jiang2025dexmimicgen} is a large-scale automated dataset covering 9 dexterous and bimanual tasks across three robot embodiments to evaluate the cross-embodiment generalization of VLA models. 
\textbf{RoboCasa}~\cite{nasiriany2024robocasa} is a large-scale simulation benchmark for everyday robotic tasks, comprising 24 atomic tabletop tasks across seven skill families, including pick-and-place, insertion, and drawer manipulation. 
On all three benchmarks, we report the \textit{average success rate} (\textbf{average SR}) over all tasks.

\pgraph{Implementation Details}
We instantiate \Ours on two representative VLA models, \textbf{UniVLA}~\cite{wang2025unified}, an autoregressive VLA with FAST action tokenization~\cite{pertsch2025fast}, and \textbf{ACG}~\cite{park2026acg}, a diffusion-based VLA with a DiT-style action head and test-time action guidance. 
We fix the candidate-group size to $K=8$ across all experiments and keep the action-chunk horizon $H$ aligned with each baseline's default ($H=5$ for SimplerEnv-WidowX, and $H=16$ for DexMG and RoboCasa). 
For reward-margin gating, we set $m_{\text{gate}}=0.05$ for UniVLA and $m_{\text{gate}}=0.01$ for ACG. 
Our A$^2$-GRPO inherits the optimization scheme of GRPO~\cite{shao2024deepseekmath}, using default hyperparameters $\eta$, and $\delta_{\max}$. 
For evaluation, we follow the official protocols: UniVLA on SimplerEnv-WidowX uses its standard protocol, while results for ACG on RoboCasa and DexMG are averaged over three random seeds.
All experiments are run on a single NVIDIA RTX PRO 6000 Blackwell GPU with 96 GB of memory.

\subsection{Main Results}

\pgraph{Comparison with Test-Time Adaptation Methods} 
As shown in \cref{tab:tta_strategy_comparison}, we compare \Ours against three representative test-time adaptation strategies (Best-of-N, LAME-style~\cite{boudiaf2022parameter}, and Tent-style~\cite{wang2020tent}) on DexMG and SimplerEnv-WidowX. Results show that confidence- and entropy-based methods yield only marginal improvements on DexMG (+1.69 to +6.17) and even degrade performance on SimplerEnv-WidowX, with LAME-style and Tent-style suffering drops of 3.12 and 2.08 points, respectively. 
In contrast, \Ours consistently achieves substantial gains over the baseline, improving the average SR by 9.92 points on DexMG (46.19\%) and 11.46 points on SimplerEnv-WidowX (81.25\%). These results demonstrate that our physics-grounded process reward, coupled with online RL-based optimization, delivers more effective and reliable test-time adaptation while maintaining a reasonable inference cost. (Further details are provided in~\cref{sec:app_imp_detail}.)

\begin{table}[!t]
\centering
\footnotesize
\caption{\textbf{Results (\%) on SimplerEnv-WidowX} across four manipulation tasks. 
$^{\dagger}$ indicates our re-evaluation using the officially released source.
}
\label{tab:simplerenv_bridge}
\setlength{\tabcolsep}{6pt} 
\renewcommand{\arraystretch}{1.0} 
\begin{tabular}{lccccc} 
\toprule 
\textbf{VLA Models} 
& \textbf{Spoon on Towel} 
& \textbf{Carrot on Plate} 
& \textbf{Stack Blocks} 
& \textbf{Eggplant in Basket} 
& \textbf{Overall} \\
\midrule
\multicolumn{6}{c}{Vanilla VLA models} \\
OpenVLA~\cite{kim2024openvla}      & 0.0   & 0.0   & 0.0   & 4.1   & 1.0 \\
RT-1-X~\cite{zitkovich2023rt}         & 0.0   & 4.2   & 0.0   & 0.0   & 1.1 \\
Octo-Base~\cite{octo_2023}          & 12.5  & 8.3   & 0.0   & 43.1  & 16.0 \\
Octo-Small~\cite{octo_2023}         & 47.2  & 9.7   & 4.2   & 56.9  & 29.5 \\
RoboVLMs~\cite{li2024towards}       & 45.8  & 20.8  & 4.2   & 79.2  & 37.5 \\
SpatialVLA~\cite{qu2025spatialvla}  & 16.7  & 25.0  & 29.2  & \textbf{100.0} & 42.7 \\
\midrule
\multicolumn{6}{c}{Post-Trained VLA models} \\
\rowcolor[gray]{0.9}
UniVLA~\cite{wang2025unified} (Baseline)    & 83.3 & 66.7  & 33.3  & 95.8  & 69.8 \\
\rowcolor[gray]{0.9}
UniVLA$^{\dagger}$ (Baseline)               & 79.2 & 58.3  & 45.8  & 95.8  & 69.8 \\
ContextVLA~\cite{jang2025contextvla}        & 60.7 & \textbf{81.3} & \textbf{78.7} & 62.0 & 70.7 \\
InternVLA-M1~\cite{chen2025internvla}       & 87.5 & 67.9  & 31.3  & \textbf{100.0} & 71.7 \\
MemoryVLA~\cite{shi2025memoryvla}           & 75.0 & 75.0  & 37.5  & \textbf{100.0} & 71.9 \\
LoLA~\cite{wang2025lola}                    & \textbf{95.8} & 58.3 & 54.2 & 79.2 & 71.9 \\
DepthVLA~\cite{yuan2025depthvla}            & 75.8 & 71.7  & 62.5  & 89.2  & 74.8 \\
Xiaomi-Robotics-0~\cite{cai2026xiaomi}      & \textbf{95.8} & 62.5 & 75.0 & 83.3 & 79.2 \\
\midrule
\multicolumn{6}{c}{Test-Time Adapted VLA models} \\
BLURR-Pi-0~\cite{ma2025blurr}               & 91.0  & 54.0  & 46.0  & 93.0  & 71.0 \\
\rowcolor{NiceViolet!15}
\textbf{\Ourvla (Ours)}                     & 87.5 & 79.2 & 62.5 & 95.8 & \textbf{81.3} \\
\bottomrule
\end{tabular}
\vspace{-4mm}
\end{table}
\begin{table}[!t]
\centering
\footnotesize
\caption{\textbf{Results (\%) on DexMG.} 
We follow the official DexMG evaluation protocol and report the mean and standard deviation over three random seeds. 
}
\label{tab:comp_DexMG}
\setlength{\tabcolsep}{5pt}
\begin{tabular}{lcccc}
\toprule
VLA Models & GR00T-N1~\cite{bjorck2025gr00t} &\cellcolor[gray]{0.9} ACG~\cite{park2026acg} (Baseline) &\cellcolor[gray]{0.9} ACG$^\dagger$  (Baseline) &\cellcolor{NiceViolet!15} \textbf{\Ourvla (Ours)} \\
\midrule
Average SR & 40.60\std{3.08} & \cellcolor[gray]{0.9} 44.00\std{2.41} &\cellcolor[gray]{0.9} 36.27\std{1.15} & \cellcolor{NiceViolet!15} \textbf{46.19\std{1.86}} \\
\bottomrule
\end{tabular}
\vspace{-2mm}
\end{table}
\begin{wraptable}{r}{0.46\columnwidth}
\vspace{-4mm}
\centering
\footnotesize
\caption{\textbf{Results (\%) on RoboCasa.}
}
\label{tab:robocasa_sota}
\vspace{-2mm}
\setlength{\tabcolsep}{2pt}
\begin{tabular}{lc}
\toprule
\textbf{VLA Models} & \textbf{Average SR} \\
\midrule
GR00T-N1-2B~\cite{bjorck2025gr00t} & 32.1 \\
BC~\cite{jia2025pointmappolicy} & 32.3 \\
$\pi_{0}$~\cite{black2024pi_0} & 38.8 \\
GWM (RoboCasa Human-50)~\cite{lu2025gwm} & 39.3 \\
GR00T-N1 + DreamGen (100 demos)~\cite{jang2025dreamgen} & 39.9 \\

\rowcolor[gray]{0.9}
ACG~\cite{park2026acg} (Baseline) & 39.3 \\
\rowcolor[gray]{0.9}
ACG$^{\dagger}$ (Baseline) & 41.2 \\

$\pi_{0}$ + Pri4R~\cite{kim2026pri4r} & 42.2 \\
GR00T-N1-DiG~\cite{zhang2025dig} & 43.2 \\

% \midrule
\rowcolor{NiceViolet!15}
\textbf{\Ourvla (Ours) } & \textbf{43.8} \\
\bottomrule
\end{tabular}
\vspace{-3mm}
\end{wraptable}

% ***************************************************************
\pgraph{Comparison with State-of-the-Art VLA Models}
Results across three benchmarks are summarized in \cref{tab:simplerenv_bridge,tab:robocasa_sota,tab:comp_DexMG}. 
Overall, \Ourvla consistently improves strong VLA baselines regardless of action-head architectures across benchmarks. 
Specifically, \Ourvla achieves an overall performance of 81.3\%, surpassing the strongest post-trained model, Xiaomi-Robotics-0~\cite{cai2026xiaomi} (79.2\%) by 2.1 points and outperforming the test-time adapted BLURR-Pi-0~\cite{ma2025blurr} (71.0\%) by a substantial margin of 10.3 points on SimplerEnv-WidowX. 
On RoboCasa and DexMG, \Ourvla likewise attains the highest average SR of 43.8\% and 46.19\%, surpassing the strongest competitors GR00T-N1-DiG~\cite{zhang2025dig} (43.2\%) and ACG~\cite{park2026acg} (44.00\%), respectively. 
These results collectively demonstrate that \Ourvla achieves new state-of-the-art performance across diverse manipulation scenarios, confirming the effectiveness and generalizability of our \Ours for VLA self-improvement at test time. 

\begin{figure}[!tbp]
\centering
\begin{subfigure}[t]{1.0\linewidth}
\label{fig:vis1}
\centering
\includegraphics[
    width=1.0\linewidth,
    trim=3cm 7cm 3cm 5.5cm,
    clip
]{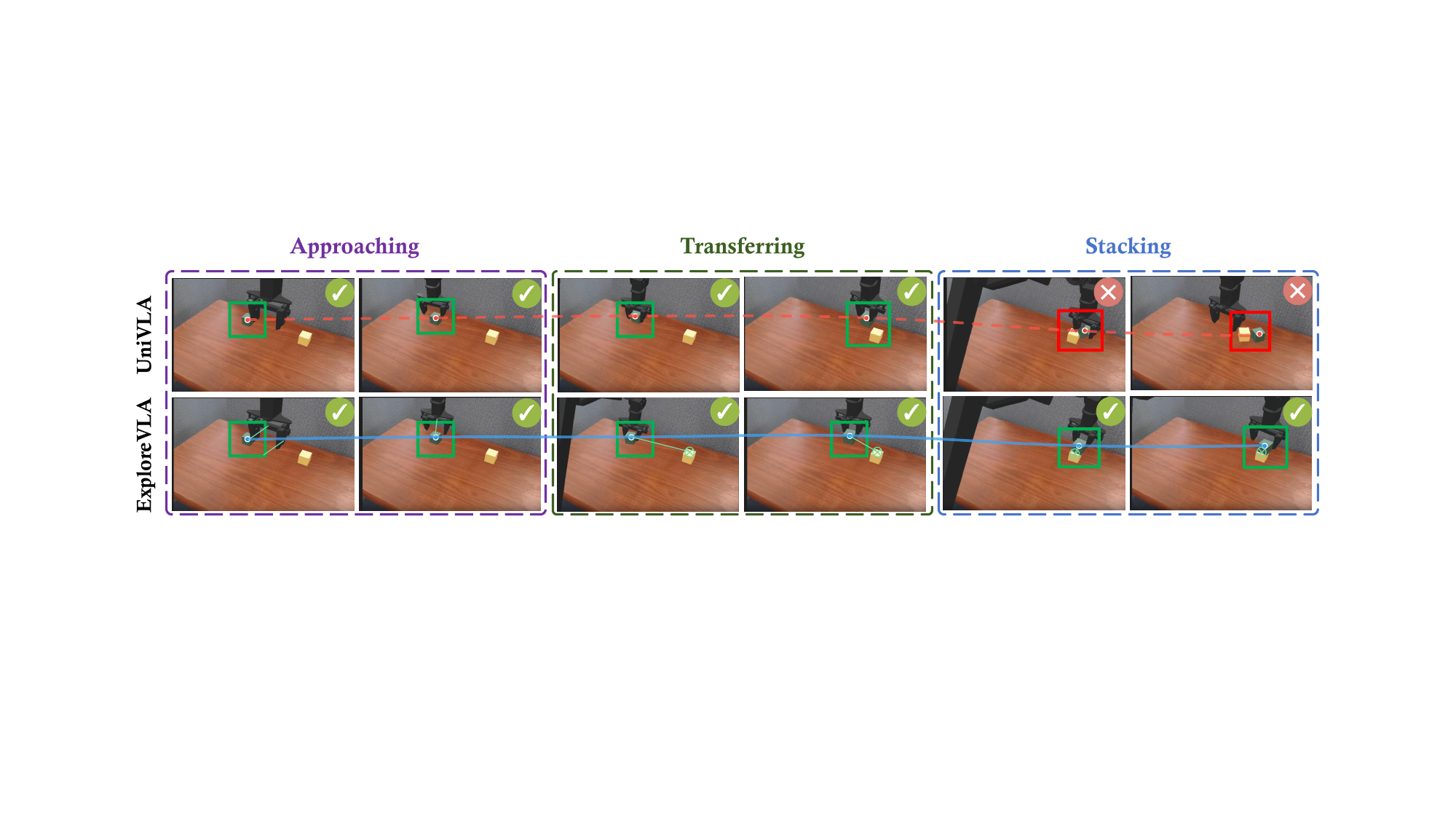}
\vspace{-5mm}
\caption{
\textbf{Task Instruction: \emph{Stack the green block on the yellow block}.}
}
\label{fig:results_stack}
\end{subfigure}

\vspace{1mm}

\begin{subfigure}[t]{1.0\linewidth}
\centering
\includegraphics[
    width=1.0\linewidth,
    trim=3cm 5.7cm 3cm 4.5cm,
    clip
]{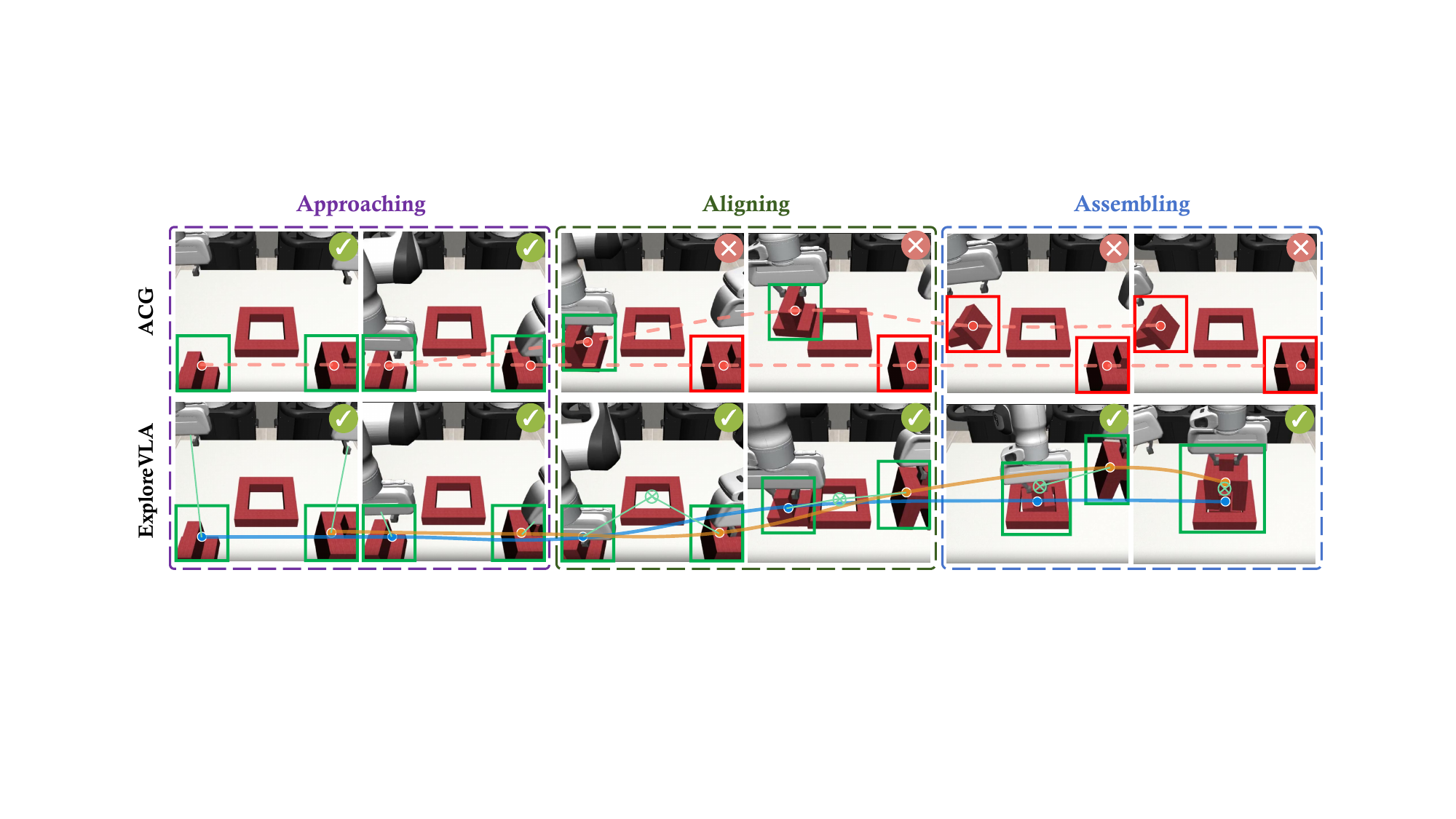}
\vspace{-5mm}
\caption{
\textbf{{Task Instruction}: \emph{Assemble the three pieces to form a block}.}
}
\label{fig:results_assembly}
\end{subfigure}

% \vspace{-1mm}
\caption{
\textbf{Qualitative comparison between \Ourvla and the baselines.} 
(a) \Ourvla maintains object-center alignment throughout the stacking task, whereas UniVLA drifts during transfer yet still proceeds with the placement. 
(b) \Ourvla's physics feedback enables coordinated bimanual actions that complete the assembly, while ACG fails to synchronize the two arms. 
}
\label{fig:results_comparison}
\vspace{-4mm}
\end{figure}

\pgraph{Qualitative Comparison} 
\cref{fig:results_comparison} presents two representative rollout visualizations. 
\Ourvla preserves precise object-center alignment throughout transfer and placement in the stacking task (\cref{fig:results_stack}) and produces well-coordinated bimanual actions that successfully mate the two parts in the assembly task (\cref{fig:results_assembly}). 
As shown by the alignment cues and motion traces, physics-grounded process rewards favor chunks that preserve object-center alignment in stacking and coordinated two-part control in assembly. These reward-guided choices ultimately provide useful feedback for online refinement. 
(Additional failure cases are provided in~\cref{sec:app_failure_case}.)

\subsection{Ablation Studies}
In this section, all ablation studies are conducted under two default settings: (\emph{i}) UniVLA (autoregressive head) on SimplerEnv-WidowX and (\emph{ii}) ACG (diffusion head) on DexMG.\footnote{For fair comparison, we hereafter report performance gains over re-evaluated baselines under the same evaluation pipeline.} 
Additional ablations on \textit{reward-margin gating} and hyperparameter settings are provided in~\cref{sec:app_abl}.

\pgraph{Effect of Coordinated Exploration-Exploitation Action-Chunk Generation} 
\cref{tab:sampling_strategy_comparison} compares \Ours with three alternative action-chunk generation strategies under each default setting. For setting (\emph{i}), we consider: 
$\triangleright$ \textit{Structured Prefix-Diverse}, which generates more fixed-length action-token sequences with different sampling profiles while applying diversity penalties to early action-prefix tokens;  
$\triangleright$ \textit{Temperature-Stratified}, yielding various candidates by sampling at a distinct temperature; and 
$\triangleright$ \textit{Stochastic Latent}, drawing more candidates via high-confidence sampling in the VLA's prior latent space. 
For setting (\emph{ii}), we compare: 
$\triangleright$ \textit{Guidance-Scale}, generating diverse candidate action chunks by varying the ACG guidance scale; 
$\triangleright$ \textit{Inference-Step}, obtaining different candidates by varying the number of flow-matching inference steps; and 
$\triangleright$ \textit{Noise-Driven}, generating various candidates by injecting different initial noise seeds or local noise perturbations into the flow-matching sampler.
From the results in \cref{tab:sampling_strategy_comparison}, we draw two key observations. 
$\blacktriangleright$ Compared to the baseline, all action-space expansion strategies yield consistent improvements (+4.62 to +11.46 points), confirming that broadening the coverage of effective actions is fundamental to unleashing the potential of test-time RL for VLA models. 
$\blacktriangleright$ Compared with these alternatives, \Ours achieves the best performance under both settings, reaching 81.25\% and 46.19\%. These gains demonstrate that explicitly coordinating exploitation and exploration groups produces more diverse yet purposeful action candidates than purely stochastic perturbations or single-axis variations, validating the effectiveness of \Ours. 

\begin{table}[!t]
\centering
\footnotesize
\caption{
\textbf{Comparison between action-chunk generation strategies for action-space expansion.}
}
\label{tab:sampling_strategy_comparison}
\setlength{\tabcolsep}{3pt}
\begin{tabularx}{\linewidth}{>{\centering\arraybackslash}p{0.33\linewidth}
>{\centering\arraybackslash}X
>{\centering\arraybackslash}p{0.17\linewidth}}
\toprule
\textbf{Methods} & \textbf{Key Idea for Candidate Generation} & \textbf{Average SR (\%)} \\
\midrule
\rowcolor[gray]{0.9}
UniVLA (Baseline) & / & 69.79 \qquad\quad\, \\
Structured Prefix-Diverse Strategy & Fixed-length action blocks with profile annealing & 77.08 (\positive{7.29}) \\
Temperature-Stratified Strategy & Generate candidates with different temperatures & 78.13 (\positive{8.34}) \\
Stochastic Latent Strategy & Isotropic Gaussian perturbation from the latent prior &\;\, 80.21 (\positive{10.42}) \\
\rowcolor{NiceViolet!15}
\textbf{Coordinated E-E Generation} & \textbf{Combine exploitation and exploration groups} &\;\, \textbf{81.25} (\positive{11.46}) \\
\midrule
\rowcolor[gray]{0.9}
ACG (Baseline) & / & 36.27 \qquad\quad\, \\
Guidance-Scale Strategy & Adjust ACG guidance scale & 41.20 (\positive{4.93}) \\
Inference-Step Strategy & Change the number of inference steps & 40.89 (\positive{4.62}) \\
Noise-Driven Strategy & Independent Gaussian noise initialization & 45.22 (\positive{8.95}) \\
\rowcolor{NiceViolet!15}
\textbf{Coordinated E-E Generation} & \textbf{Combine exploitation and exploration groups} &\;\,\textbf{46.19} (\positive{9.92}) \\
\bottomrule
\end{tabularx}
\vspace{-4mm}
\end{table}

\begin{wraptable}{r}{0.54\columnwidth}
\vspace{-4mm}
\centering
\footnotesize
\caption{\textbf{Ablation on candidate action-chunk group.}
}
\label{tab:candidate_composition}
\vspace{-2mm}
\setlength{\tabcolsep}{2pt}
\begin{tabular}{ccccc}
\toprule
\textbf{Methods} 
& \textbf{$\mathcal{G}^{\text{exploit}}_{\mathcal{D}}$} 
& \textbf{$\mathcal{G}^{\text{explore}}_{\mathcal{D}}$} 
& \textbf{UniVLA} & \textbf{ACG} \\
\midrule
Exploitation-Only Generation     & \cmark & \xmark & 80.21 & 45.22 \\
Exploration-Only Generation    & \xmark & \cmark & 73.96 & 44.44 \\
\rowcolor{NiceViolet!15}
\textbf{Coordinated E-E Generation}                  & \cmark & \cmark & \textbf{81.25} & \textbf{46.19} \\
\bottomrule
\end{tabular}
\vskip -0.1in
\end{wraptable}

\pgraph{Impact of $\mathcal{G}^{\text{exploit}}_{\mathcal{D}}$ and $\mathcal{G}^{\text{explore}}_{\mathcal{D}}$}
\cref{tab:candidate_composition} further analyzes the contributions of the two action-chunk groups defined in~\cref{eq:two-groups}. The results show that exploitation-only consistently outperforms exploration-only under both default settings (80.21\% vs.\ 73.96\%; 45.22\% vs.\ 44.44\%), indicating that high-confidence candidates provide a more reliable foundation than purely exploratory ones. Importantly, combining both groups achieves the best performance, confirming that $\mathcal{G}^{\text{exploit}}_{\mathcal{D}}$ and $\mathcal{G}^{\text{explore}}_{\mathcal{D}}$ are complementary. Exploitation anchors stability, while exploration broadens coverage of effective actions. 

\pgraph{Effect of Physics-Grounded Process Reward}
\cref{tab:reward_comparison} compares our reward design against three alternatives:
$\triangleright$ \textit{Semantic Alignment}, which scores each candidate action chunk by the cosine similarity between its resulting observation and the given task instruction; 
$\triangleright$ \textit{Temporal Consistency}, scoring action chunks with smooth short-horizon dynamics by penalizing abrupt changes between consecutive actions; and 
$\triangleright$ \textit{Intra-Group Consensus}, where each candidate is scored using its agreement with the remaining action chunks in the same group. 
From the results, we observe that while all three alternatives provide only marginal gains over the baseline (+1.04 to +3.39 points), our process reward delivers substantially larger improvements of +11.46 and +9.92 points under both default settings, surpassing the strongest alternative by over 6 points. 
This pronounced gap suggests that dense physical interaction feedback directly reflects the actual outcomes of executed actions, offering more informative supervision for effective test-time adaptation. 

\begin{table}[!ht]
\centering
\footnotesize
\vspace{-4mm}
\caption{\textbf{Comparison of reward designs.}
Physics-grounded process rewards preserve informative feedback and yield the best test-time adaptation performance.
}
\label{tab:reward_comparison}
\setlength{\tabcolsep}{5pt}
\begin{tabular}{cccc}
\toprule
\textbf{Methods} & \textbf{Key Signal in Reward} 
&\textbf{UniVLA} 
% Setting (\emph{i})
&\textbf{ACG} 
% Setting (\emph{ii})
\\
\midrule
\rowcolor[gray]{0.9}
Baseline & / 
&69.79 \qquad\quad\, 
&36.27 \qquad\quad\, 
\\ 
Semantic Alignment Reward & Text-image alignment 
& 71.88 (\positive{2.09}) 
& 37.81  (\positive{1.54}) 
\\
Temporal Consistency Reward & Intra-sequence smoothness 
& 72.08 (\positive{2.29}) 
& 39.66  (\positive{3.39}) 
\\
Intra-Group Consensus Reward & Group agreement across samples 
& 70.83  (\positive{1.04}) 
& 39.66  (\positive{3.39}) 
\\
\rowcolor{NiceViolet!15}
\textbf{Physics-Grounded Process Reward} & Dense physical interaction feedback 
&\; \textbf{81.25} (\positive{11.46})
&\, \textbf{46.19} (\positive{9.92}) 
\\
\bottomrule
\end{tabular}
\vspace{-4mm}
\end{table}

\section{Conclusion}
In this work, we investigate test-time reinforcement learning for VLA models and propose \Ours, a framework for simulator-based online VLA self-improvement.
Within \Ours, exploitation-exploration action-chunk generation expands the effective action space, while physics-grounded process rewards provide feedback for online policy adaptation through A$^2$-GRPO.
Extensive evaluations on SimplerEnv-WidowX, RoboCasa, and DexMG demonstrate the effectiveness of \Ours in improving both autoregressive and diffusion-based VLA backbones across diverse tasks.

\clearpage
\newpage

\section*{Acknowledgements}
This work was supported by the National Natural Science Foundation of China (Grant Nos. 62322113, 62376156), as well as the Shanghai Municipal Special Program for Basic Research on General AI Foundation Models (Grant No. 2025SHZDZX025G15).

{
\small
\bibliography{main}
\bibliographystyle{plainnat}
}

\newpage
\section*{NeurIPS Paper Checklist}

\begin{enumerate}

\item {\bf Claims}
    \item[] Question: Do the main claims made in the abstract and introduction accurately reflect the paper's contributions and scope?
    \item[] Answer: \answerYes{} % Replace by \answerYes{}, \answerNo{}, or \answerNA{}.
    \item[] Justification: The main claims made in the abstract and introduction accurately reflect our paper's contributions and scope.
    % \justificationTODO{}
    \item[] Guidelines:
    \begin{itemize}
        \item The answer NA means that the abstract and introduction do not include the claims made in the paper.
        \item The abstract and/or introduction should clearly state the claims made, including the contributions made in the paper and important assumptions and limitations. A No or NA answer to this question will not be perceived well by the reviewers. 
        \item The claims made should match theoretical and experimental results, and reflect how much the results can be expected to generalize to other settings. 
        \item It is fine to include aspirational goals as motivation as long as it is clear that these goals are not attained by the paper. 
    \end{itemize}

\item {\bf Limitations}
    \item[] Question: Does the paper discuss the limitations of the work performed by the authors?
    \item[] Answer: \answerYes{} % Replace by \answerYes{}, \answerNo{}, or \answerNA{}.
    \item[] Justification: We discuss the limitations and representative failure cases in Appendix A.3.
    \item[] Guidelines:
    \begin{itemize}
        \item The answer NA means that the paper has no limitation while the answer No means that the paper has limitations, but those are not discussed in the paper. 
        \item The authors are encouraged to create a separate "Limitations" section in their paper.
        \item The paper should point out any strong assumptions and how robust the results are to violations of these assumptions (e.g., independence assumptions, noiseless settings, model well-specification, asymptotic approximations only holding locally). The authors should reflect on how these assumptions might be violated in practice and what the implications would be.
        \item The authors should reflect on the scope of the claims made, e.g., if the approach was only tested on a few datasets or with a few runs. In general, empirical results often depend on implicit assumptions, which should be articulated.
        \item The authors should reflect on the factors that influence the performance of the approach. For example, a facial recognition algorithm may perform poorly when image resolution is low or images are taken in low lighting. Or a speech-to-text system might not be used reliably to provide closed captions for online lectures because it fails to handle technical jargon.
        \item The authors should discuss the computational efficiency of the proposed algorithms and how they scale with dataset size.
        \item If applicable, the authors should discuss possible limitations of their approach to address problems of privacy and fairness.
        \item While the authors might fear that complete honesty about limitations might be used by reviewers as grounds for rejection, a worse outcome might be that reviewers discover limitations that aren't acknowledged in the paper. The authors should use their best judgment and recognize that individual actions in favor of transparency play an important role in developing norms that preserve the integrity of the community. Reviewers will be specifically instructed to not penalize honesty concerning limitations.
    \end{itemize}

\item {\bf Theory assumptions and proofs}
    \item[] Question: For each theoretical result, does the paper provide the full set of assumptions and a complete (and correct) proof?
    \item[] Answer: \answerNA{} % Replace by \answerYes{}, \answerNo{}, or \answerNA{}.
    \item[] Justification: This paper does not include theoretical results. 
    \item[] Guidelines:
    \begin{itemize}
        \item The answer NA means that the paper does not include theoretical results. 
        \item All the theorems, formulas, and proofs in the paper should be numbered and cross-referenced.
        \item All assumptions should be clearly stated or referenced in the statement of any theorems.
        \item The proofs can either appear in the main paper or the supplemental material, but if they appear in the supplemental material, the authors are encouraged to provide a short proof sketch to provide intuition. 
        \item Inversely, any informal proof provided in the core of the paper should be complemented by formal proofs provided in appendix or supplemental material.
        \item Theorems and Lemmas that the proof relies upon should be properly referenced. 
    \end{itemize}

    \item {\bf Experimental result reproducibility}
    \item[] Question: Does the paper fully disclose all the information needed to reproduce the main experimental results of the paper to the extent that it affects the main claims and/or conclusions of the paper (regardless of whether the code and data are provided or not)?
    \item[] Answer: \answerYes{} % Replace by \answerYes{}, \answerNo{}, or \answerNA{}.
    \item[] Justification: We provide all implementation details.
    \item[] Guidelines:
    \begin{itemize}
        \item The answer NA means that the paper does not include experiments.
        \item If the paper includes experiments, a No answer to this question will not be perceived well by the reviewers: Making the paper reproducible is important, regardless of whether the code and data are provided or not.
        \item If the contribution is a dataset and/or model, the authors should describe the steps taken to make their results reproducible or verifiable. 
        \item Depending on the contribution, reproducibility can be accomplished in various ways. For example, if the contribution is a novel architecture, describing the architecture fully might suffice, or if the contribution is a specific model and empirical evaluation, it may be necessary to either make it possible for others to replicate the model with the same dataset, or provide access to the model. In general, releasing code and data is often one good way to accomplish this, but reproducibility can also be provided via detailed instructions for how to replicate the results, access to a hosted model (e.g., in the case of a large language model), releasing of a model checkpoint, or other means that are appropriate to the research performed.
        \item While NeurIPS does not require releasing code, the conference does require all submissions to provide some reasonable avenue for reproducibility, which may depend on the nature of the contribution. For example
        \begin{enumerate}
            \item If the contribution is primarily a new algorithm, the paper should make it clear how to reproduce that algorithm.
            \item If the contribution is primarily a new model architecture, the paper should describe the architecture clearly and fully.
            \item If the contribution is a new model (e.g., a large language model), then there should either be a way to access this model for reproducing the results or a way to reproduce the model (e.g., with an open-source dataset or instructions for how to construct the dataset).
            \item We recognize that reproducibility may be tricky in some cases, in which case authors are welcome to describe the particular way they provide for reproducibility. In the case of closed-source models, it may be that access to the model is limited in some way (e.g., to registered users), but it should be possible for other researchers to have some path to reproducing or verifying the results.
        \end{enumerate}
    \end{itemize}

\item {\bf Open access to data and code}
    \item[] Question: Does the paper provide open access to the data and code, with sufficient instructions to faithfully reproduce the main experimental results, as described in supplemental material?
    \item[] Answer: \answerYes{} % Replace by \answerYes{}, \answerNo{}, or \answerNA{}.
    \item[] Justification: We will soon release our code. 
    \item[] Guidelines:
    \begin{itemize}
        \item The answer NA means that paper does not include experiments requiring code.
        \item Please see the NeurIPS code and data submission guidelines (\url{https://nips.cc/public/guides/CodeSubmissionPolicy}) for more details.
        \item While we encourage the release of code and data, we understand that this might not be possible, so “No” is an acceptable answer. Papers cannot be rejected simply for not including code, unless this is central to the contribution (e.g., for a new open-source benchmark).
        \item The instructions should contain the exact command and environment needed to run to reproduce the results. See the NeurIPS code and data submission guidelines (\url{https://nips.cc/public/guides/CodeSubmissionPolicy}) for more details.
        \item The authors should provide instructions on data access and preparation, including how to access the raw data, preprocessed data, intermediate data, and generated data, etc.
        \item The authors should provide scripts to reproduce all experimental results for the new proposed method and baselines. If only a subset of experiments are reproducible, they should state which ones are omitted from the script and why.
        \item At submission time, to preserve anonymity, the authors should release anonymized versions (if applicable).
        \item Providing as much information as possible in supplemental material (appended to the paper) is recommended, but including URLs to data and code is permitted.
    \end{itemize}

\item {\bf Experimental setting/details}
    \item[] Question: Does the paper specify all the training and test details (e.g., data splits, hyperparameters, how they were chosen, type of optimizer, etc.) necessary to understand the results?
    \item[] Answer: \answerYes{} % Replace by \answerYes{}, \answerNo{}, or \answerNA{}.
    \item[] Justification: We provide all the experimental details.
    \item[] Guidelines:
    \begin{itemize}
        \item The answer NA means that the paper does not include experiments.
        \item The experimental setting should be presented in the core of the paper to a level of detail that is necessary to appreciate the results and make sense of them.
        \item The full details can be provided either with the code, in appendix, or as supplemental material.
    \end{itemize}

\item {\bf Experiment statistical significance}
    \item[] Question: Does the paper report error bars suitably and correctly defined or other appropriate information about the statistical significance of the experiments?
    \item[] Answer: \answerNo{} % Replace by \answerYes{}, \answerNo{}, or \answerNA{}.
    \item[] Justification: We use official evaluation protocols provided by the corresponding benchmarks. 
    \item[] Guidelines:
    \begin{itemize}
        \item The answer NA means that the paper does not include experiments.
        \item The authors should answer "Yes" if the results are accompanied by error bars, confidence intervals, or statistical significance tests, at least for the experiments that support the main claims of the paper.
        \item The factors of variability that the error bars are capturing should be clearly stated (for example, train/test split, initialization, random drawing of some parameter, or overall run with given experimental conditions).
        \item The method for calculating the error bars should be explained (closed form formula, call to a library function, bootstrap, etc.)
        \item The assumptions made should be given (e.g., Normally distributed errors).
        \item It should be clear whether the error bar is the standard deviation or the standard error of the mean.
        \item It is OK to report 1-sigma error bars, but one should state it. The authors should preferably report a 2-sigma error bar than state that they have a 96\% CI, if the hypothesis of Normality of errors is not verified.
        \item For asymmetric distributions, the authors should be careful not to show in tables or figures symmetric error bars that would yield results that are out of range (e.g. negative error rates).
        \item If error bars are reported in tables or plots, The authors should explain in the text how they were calculated and reference the corresponding figures or tables in the text.
    \end{itemize}

\item {\bf Experiments compute resources}
    \item[] Question: For each experiment, does the paper provide sufficient information on the computer resources (type of compute workers, memory, time of execution) needed to reproduce the experiments?
    \item[] Answer: \answerYes{} % Replace by \answerYes{}, \answerNo{}, or \answerNA{}.
    \item[] Justification:  We provide all the implementation details.
    \item[] Guidelines:
    \begin{itemize}
        \item The answer NA means that the paper does not include experiments.
        \item The paper should indicate the type of compute workers CPU or GPU, internal cluster, or cloud provider, including relevant memory and storage.
        \item The paper should provide the amount of compute required for each of the individual experimental runs as well as estimate the total compute. 
        \item The paper should disclose whether the full research project required more compute than the experiments reported in the paper (e.g., preliminary or failed experiments that didn't make it into the paper). 
    \end{itemize}
    
\item {\bf Code of ethics}
    \item[] Question: Does the research conducted in the paper conform, in every respect, with the NeurIPS Code of Ethics \url{https://neurips.cc/public/EthicsGuidelines}?
    \item[] Answer: \answerYes{} % Replace by \answerYes{}, \answerNo{}, or \answerNA{}.
    \item[] Justification: We have checked our work. 
    \item[] Guidelines:
    \begin{itemize}
        \item The answer NA means that the authors have not reviewed the NeurIPS Code of Ethics.
        \item If the authors answer No, they should explain the special circumstances that require a deviation from the Code of Ethics.
        \item The authors should make sure to preserve anonymity (e.g., if there is a special consideration due to laws or regulations in their jurisdiction).
    \end{itemize}

\item {\bf Broader impacts}
    \item[] Question: Does the paper discuss both potential positive societal impacts and negative societal impacts of the work performed?
    \item[] Answer: \answerYes{} % Replace by \answerYes{}, \answerNo{}, or \answerNA{}.
    \item[] Justification: We discuss this in the conclusion and introduction sections. 
    \item[] Guidelines:
    \begin{itemize}
        \item The answer NA means that there is no societal impact of the work performed.
        \item If the authors answer NA or No, they should explain why their work has no societal impact or why the paper does not address societal impact.
        \item Examples of negative societal impacts include potential malicious or unintended uses (e.g., disinformation, generating fake profiles, surveillance), fairness considerations (e.g., deployment of technologies that could make decisions that unfairly impact specific groups), privacy considerations, and security considerations.
        \item The conference expects that many papers will be foundational research and not tied to particular applications, let alone deployments. However, if there is a direct path to any negative applications, the authors should point it out. For example, it is legitimate to point out that an improvement in the quality of generative models could be used to generate deepfakes for disinformation. On the other hand, it is not needed to point out that a generic algorithm for optimizing neural networks could enable people to train models that generate Deepfakes faster.
        \item The authors should consider possible harms that could arise when the technology is being used as intended and functioning correctly, harms that could arise when the technology is being used as intended but gives incorrect results, and harms following from (intentional or unintentional) misuse of the technology.
        \item If there are negative societal impacts, the authors could also discuss possible mitigation strategies (e.g., gated release of models, providing defenses in addition to attacks, mechanisms for monitoring misuse, mechanisms to monitor how a system learns from feedback over time, improving the efficiency and accessibility of ML).
    \end{itemize}
    
\item {\bf Safeguards}
    \item[] Question: Does the paper describe safeguards that have been put in place for responsible release of data or models that have a high risk for misuse (e.g., pretrained language models, image generators, or scraped datasets)?
    \item[] Answer: \answerNA{} % Replace by \answerYes{}, \answerNo{}, or \answerNA{}.
    \item[] Justification: The paper poses no such risks.
    \item[] Guidelines:
    \begin{itemize}
        \item The answer NA means that the paper poses no such risks.
        \item Released models that have a high risk for misuse or dual-use should be released with necessary safeguards to allow for controlled use of the model, for example by requiring that users adhere to usage guidelines or restrictions to access the model or implementing safety filters. 
        \item Datasets that have been scraped from the Internet could pose safety risks. The authors should describe how they avoided releasing unsafe images.
        \item We recognize that providing effective safeguards is challenging, and many papers do not require this, but we encourage authors to take this into account and make a best faith effort.
    \end{itemize}

\item {\bf Licenses for existing assets}
    \item[] Question: Are the creators or original owners of assets (e.g., code, data, models), used in the paper, properly credited and are the license and terms of use explicitly mentioned and properly respected?
    \item[] Answer: \answerYes{} % Replace by \answerYes{}, \answerNo{}, or \answerNA{}.
    \item[] Justification: All are properly referred to.
    \item[] Guidelines:
    \begin{itemize}
        \item The answer NA means that the paper does not use existing assets.
        \item The authors should cite the original paper that produced the code package or dataset.
        \item The authors should state which version of the asset is used and, if possible, include a URL.
        \item The name of the license (e.g., CC-BY 4.0) should be included for each asset.
        \item For scraped data from a particular source (e.g., website), the copyright and terms of service of that source should be provided.
        \item If assets are released, the license, copyright information, and terms of use in the package should be provided. For popular datasets, \url{paperswithcode.com/datasets} has curated licenses for some datasets. Their licensing guide can help determine the license of a dataset.
        \item For existing datasets that are re-packaged, both the original license and the license of the derived asset (if it has changed) should be provided.
        \item If this information is not available online, the authors are encouraged to reach out to the asset's creators.
    \end{itemize}

\item {\bf New assets}
    \item[] Question: Are new assets introduced in the paper well documented and is the documentation provided alongside the assets?
    \item[] Answer: \answerNA{} % Replace by \answerYes{}, \answerNo{}, or \answerNA{}.
    \item[] Justification: The paper does not release new assets.
    \item[] Guidelines:
    \begin{itemize}
        \item The answer NA means that the paper does not release new assets.
        \item Researchers should communicate the details of the dataset/code/model as part of their submissions via structured templates. This includes details about training, license, limitations, etc. 
        \item The paper should discuss whether and how consent was obtained from people whose asset is used.
        \item At submission time, remember to anonymize your assets (if applicable). You can either create an anonymized URL or include an anonymized zip file.
    \end{itemize}

\item {\bf Crowdsourcing and research with human subjects}
    \item[] Question: For crowdsourcing experiments and research with human subjects, does the paper include the full text of instructions given to participants and screenshots, if applicable, as well as details about compensation (if any)? 
    \item[] Answer: \answerNA{} % Replace by \answerYes{}, \answerNo{}, or \answerNA{}.
    \item[] Justification: No such experiments. 
    \item[] Guidelines:
    \begin{itemize}
        \item The answer NA means that the paper does not involve crowdsourcing nor research with human subjects.
        \item Including this information in the supplemental material is fine, but if the main contribution of the paper involves human subjects, then as much detail as possible should be included in the main paper. 
        \item According to the NeurIPS Code of Ethics, workers involved in data collection, curation, or other labor should be paid at least the minimum wage in the country of the data collector. 
    \end{itemize}

\item {\bf Institutional review board (IRB) approvals or equivalent for research with human subjects}
    \item[] Question: Does the paper describe potential risks incurred by study participants, whether such risks were disclosed to the subjects, and whether Institutional Review Board (IRB) approvals (or an equivalent approval/review based on the requirements of your country or institution) were obtained?
    \item[] Answer: \answerNA{} % Replace by \answerYes{}, \answerNo{}, or \answerNA{}.
    \item[] Justification: No such experiments.
    \item[] Guidelines:
    \begin{itemize}
        \item The answer NA means that the paper does not involve crowdsourcing nor research with human subjects.
        \item Depending on the country in which research is conducted, IRB approval (or equivalent) may be required for any human subjects research. If you obtained IRB approval, you should clearly state this in the paper. 
        \item We recognize that the procedures for this may vary significantly between institutions and locations, and we expect authors to adhere to the NeurIPS Code of Ethics and the guidelines for their institution. 
        \item For initial submissions, do not include any information that would break anonymity (if applicable), such as the institution conducting the review.
    \end{itemize}

\item {\bf Declaration of LLM usage}
    \item[] Question: Does the paper describe the usage of LLMs if it is an important, original, or non-standard component of the core methods in this research? Note that if the LLM is used only for writing, editing, or formatting purposes and does not impact the core methodology, scientific rigorousness, or originality of the research, declaration is not required.
    %this research? 
    \item[] Answer: \answerNA{} % Replace by \answerYes{}, \answerNo{}, or \answerNA{}.
    \item[] Justification: LLM is used for paper polishing. 
    \item[] Guidelines:
    \begin{itemize}
        \item The answer NA means that the core method development in this research does not involve LLMs as any important, original, or non-standard components.
        \item Please refer to our LLM policy (\url{https://neurips.cc/Conferences/2025/LLM}) for what should or should not be described.
    \end{itemize}

\end{enumerate}

\newpage
\appendix
\section{Appendix}
\label{sec:app_exp}

\subsection{Additional Ablation Study}
\label{sec:app_abl}
\begin{figure}[htbp]
    \centering
    \captionsetup[subfigure]{font=small}

    \begin{subfigure}[t]{0.44\linewidth}
        \centering
        \includegraphics[width=1.0\linewidth]{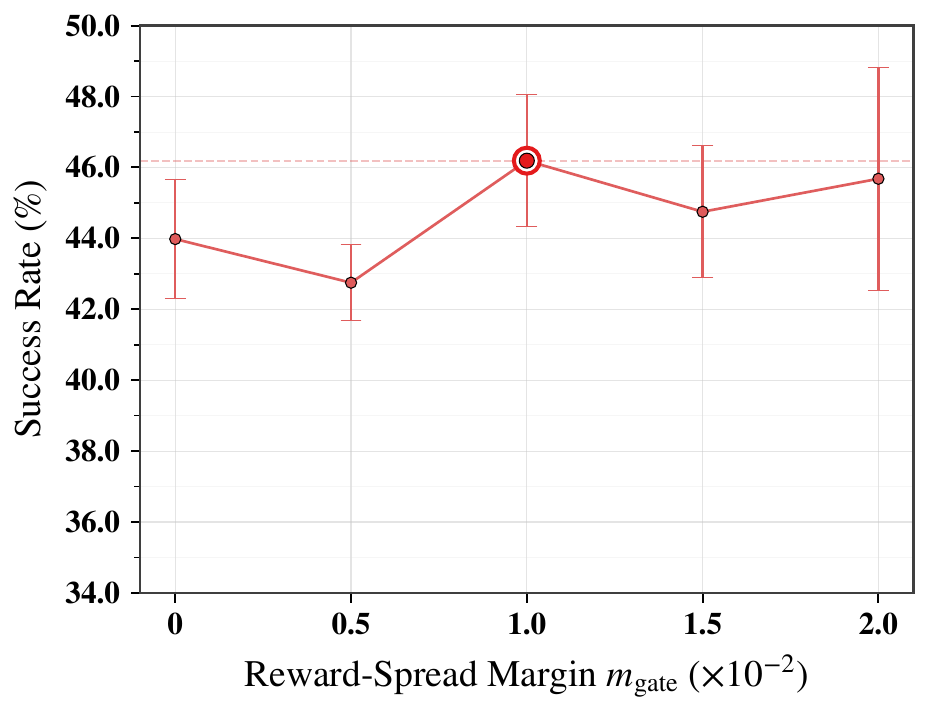}
        \caption{DexMG.}
        \label{fig:ablation_gate_dexmg}
    \end{subfigure}
    \hspace{0.04\linewidth}
    \begin{subfigure}[t]{0.44\linewidth}
        \centering
        \includegraphics[width=1.0\linewidth]{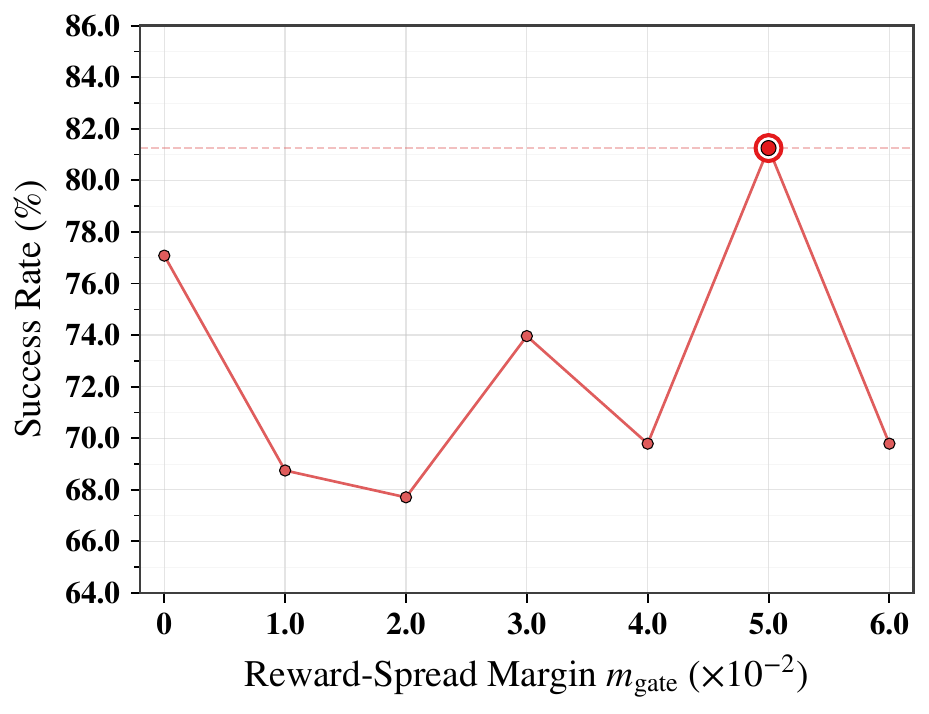}
        \caption{SimplerEnv-WidowX.}
        \label{fig:ablation_gate_simpler}
    \end{subfigure}

    \caption{
    \textbf{Effect of the reward-margin gating threshold $m_{\text{gate}}$.}
    We vary $m_{\text{gate}}$ on DexMG and SimplerEnv-WidowX.
    Highlighted points indicate the default settings used in the main experiments, and error bars on DexMG denote standard deviations over three random seeds.
    }
    \label{fig:ablation_gate}
\end{figure}

\pgraph{Impact of Reward-Margin Gating}
We ablate the reward-margin gate threshold $m_\text{gate}$ in \cref{fig:ablation_gate}.
A moderate threshold achieves the best performance on both DexMG and SimplerEnv-WidowX.
When $m_\text{gate}$ is too small, A$^2$-GRPO may admit updates from weak reward margins among candidate action chunks, introducing noisy gradients into test-time policy optimization.
When $m_\text{gate}$ is too large, many reward-discriminative candidate groups are skipped, limiting the conversion of physics-grounded process rewards into online policy improvement. 
{These results show that reward-margin gating is important for filtering unreliable group feedback and stabilizing A$^2$-GRPO updates.}

\begin{figure}[htbp]
    \centering
    \captionsetup[subfigure]{font=small}

    \begin{subfigure}[t]{0.44\linewidth}
        \centering
        \includegraphics[width=1.0\linewidth]{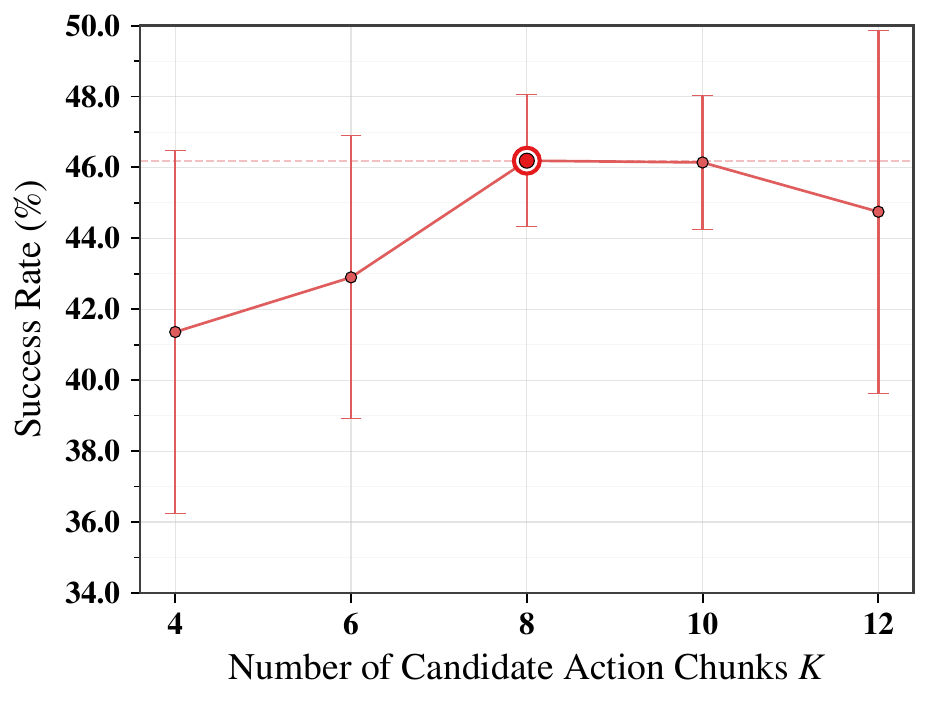}
        \caption{DexMG.}
        \label{fig:ablation_number_dexmg}
    \end{subfigure}
    \hspace{0.04\linewidth}
    \begin{subfigure}[t]{0.44\linewidth}
        \centering
        \includegraphics[width=1.0\linewidth]{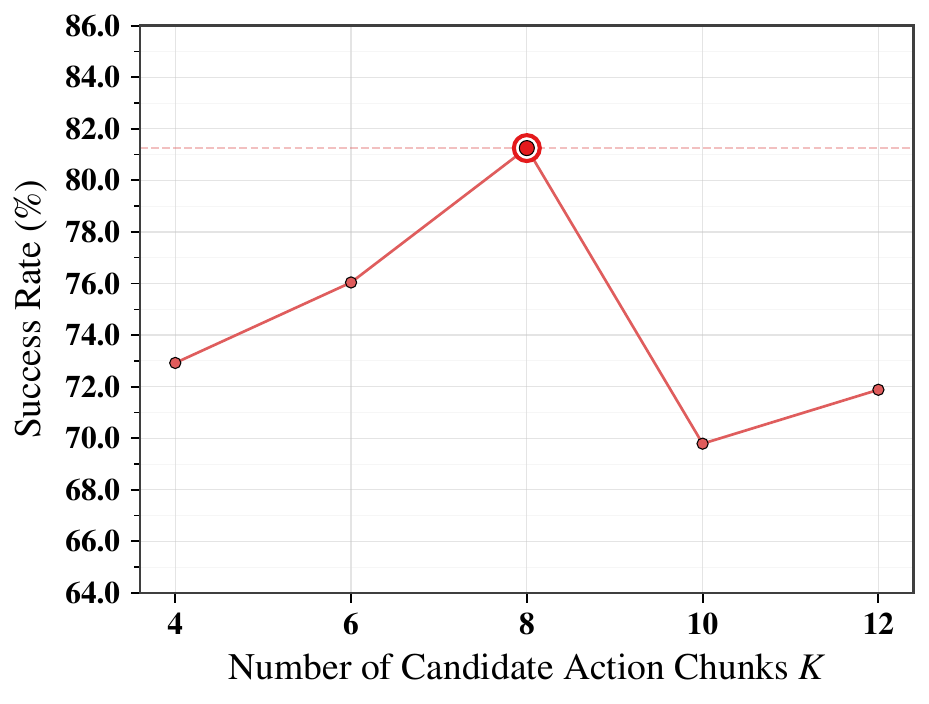}
        \caption{SimplerEnv-WidowX.}
        \label{fig:ablation_number_simpler}
    \end{subfigure}

    \caption{
    \textbf{Effect of the candidate-group size $K$.}
    We vary $K$ on DexMG and SimplerEnv-WidowX.
    Highlighted points indicate the default settings used in the main experiments, and error bars on DexMG denote standard deviations over three random seeds.
    }
    \label{fig:ablation_number}
\end{figure}

\pgraph{Impact of the Number of Candidate Action Chunks}
We further vary the number of candidate action chunks $K$ in \cref{fig:ablation_number}.
Increasing $K$ improves performance at first, since a larger candidate group broadens the effective action-space coverage and provides more reward-discriminative chunks for physics-grounded evaluation.
However, performance saturates or slightly declines when $K$ becomes too large, as additional candidates introduce more redundant rollouts and increase the cost of process-reward evaluation.
Overall, $K=8$ provides a strong balance between test-time adaptation performance and computational efficiency.

\begin{figure}[!tbp]
    \centering
    \begin{subfigure}[t]{1.0\linewidth}
        \centering
        \includegraphics[
            width=1.0\linewidth,
            trim=3.8cm 7.8cm 3.7cm 7.4cm,
            clip
        ]{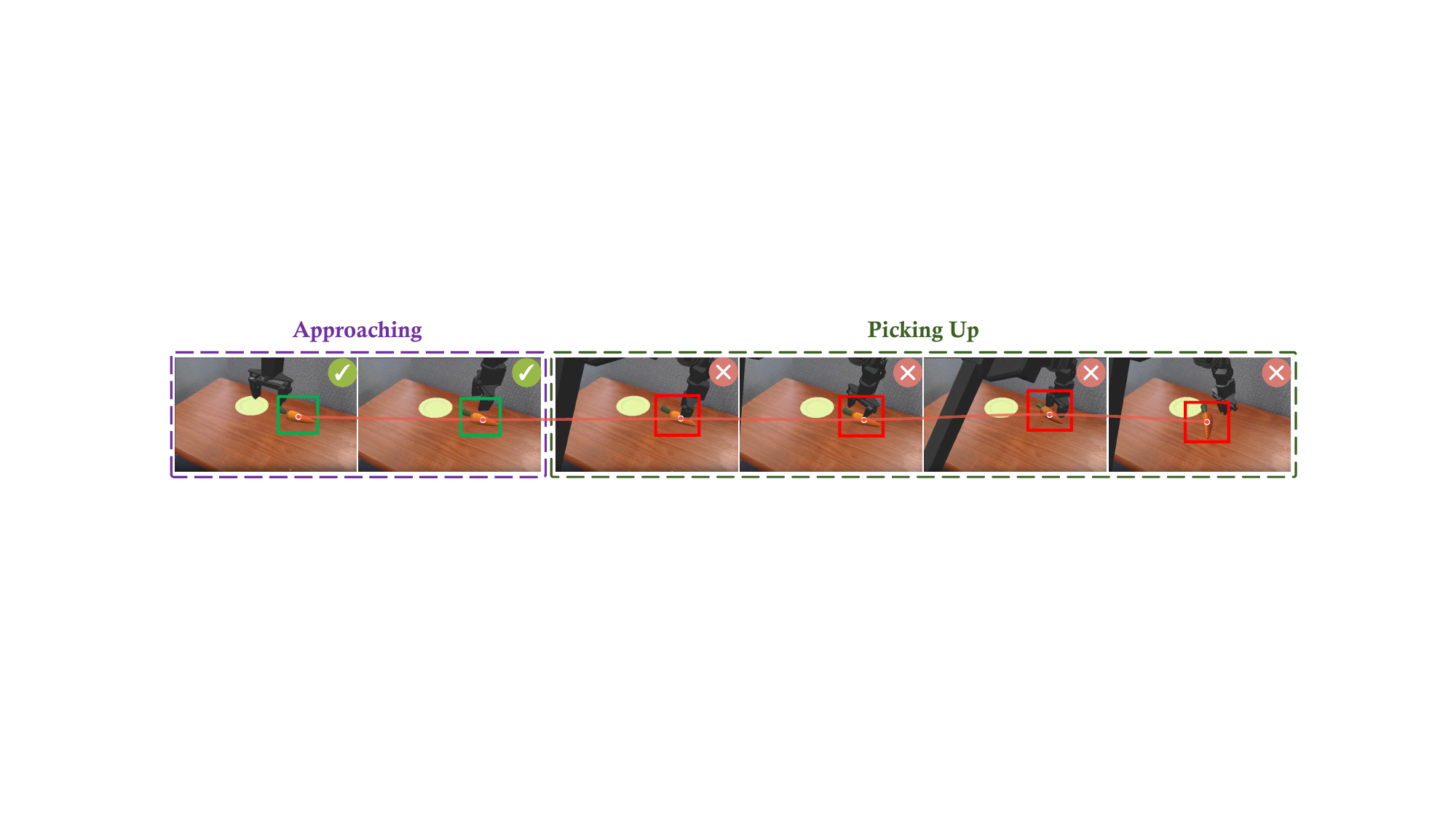}
        \vspace{-5mm}
        \caption{
        \textbf{Task Instruction: \emph{Put the carrot on the plate}.}
        }
        \label{fig:results_carrot}
    \end{subfigure}

    \vspace{1mm}

    \begin{subfigure}[t]{1.0\linewidth}
        \centering
        \includegraphics[
            width=1.0\linewidth,
            trim=3.4cm 7.5cm 3.8cm 6.8cm,
            clip
        ]{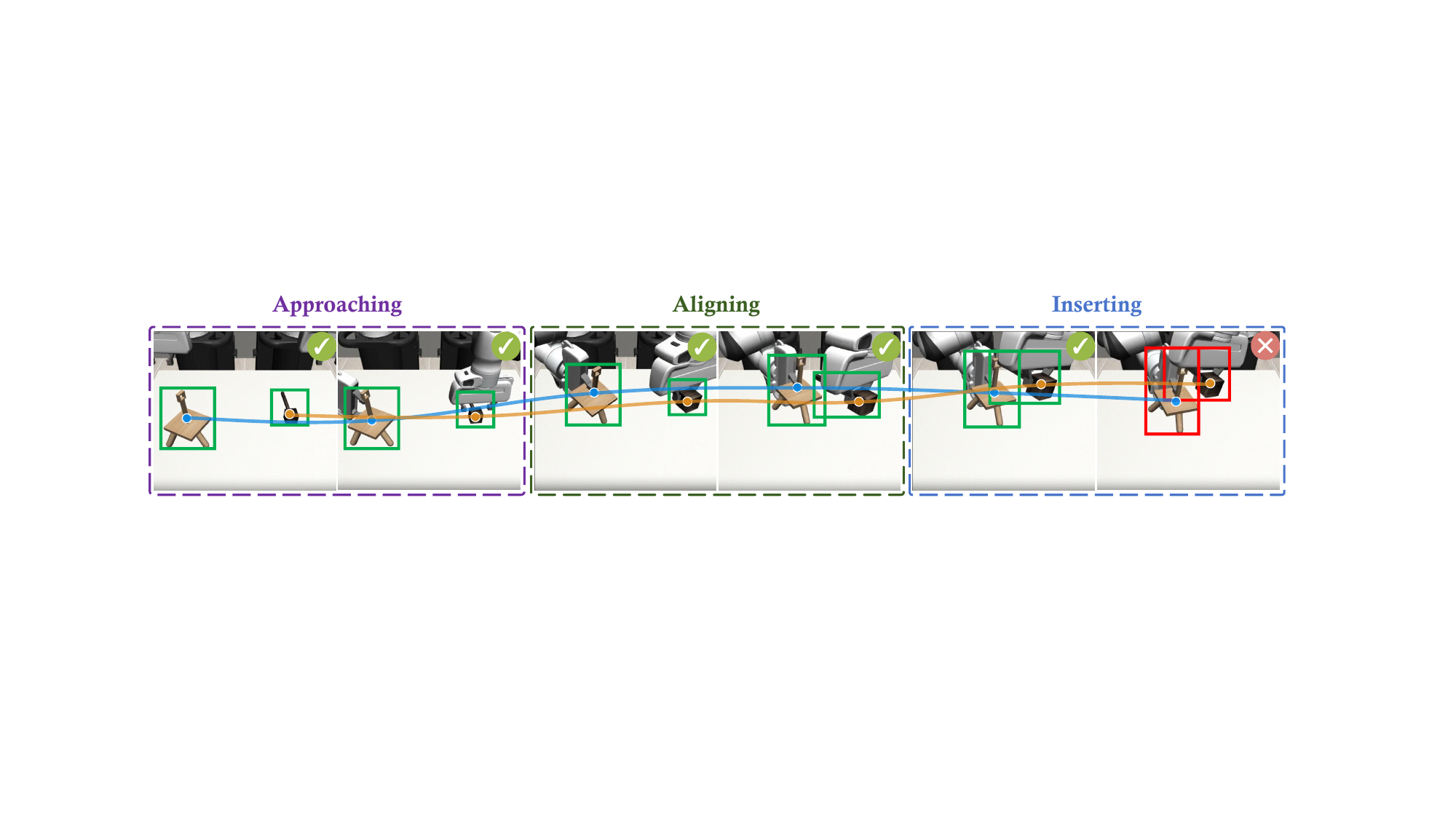}
        \vspace{-5mm}
        \caption{
        \textbf{Task Instruction: \emph{Pick up the thread and insert it into the ring}.}
        }
        \label{fig:results_insert}
    \end{subfigure}

    \caption{
    \textbf{Failure case study of \Ourvla.}
    (a) \Ourvla approaches and contacts the carrot but fails to establish a secure grasp during pick-up, leaving the carrot on the table instead of transferring it to the plate.
    (b) \Ourvla aligns the thread with the ring direction, but the ring slightly shifts while being held by the other arm, resulting in an unsuccessful insertion.
    }
    \label{fig:failure_case}
    \vspace{-4mm}
\end{figure}

\subsection{Additional Comparisons with Test-Time Adaptation Methods}
\label{sec:app_imp_detail}

\pgraph{Details on Compared Test-Time Adaptation Methods} 
We compare \Ours with representative test-time strategies in two categories.
Local self-supervised adaptation, represented by Tent-style, updates the VLA from the current test input to mitigate distribution shift, but lacks external feedback on action quality.
Inference-time selection, represented by Best-of-\(N\) and LAME-style, selects an action chunk at the current decision step, but does not accumulate experience through parameter updates.
For a fair comparison, we perform hyperparameter search on their key hyperparameters (KHP) and report their best performance.
All methods share the same rollout interface and backbone-specific action decoding pipeline as \Ours.
Specifically,
\begin{itemize}
    \item \textbf{Best-of-\(N\)} removes A$^2$-GRPO and directly executes the highest-scoring action chunk among sampled candidates.
    KHP is the number of candidate action chunks \((N)\).
    \item \textbf{LAME-style}~\cite{boudiaf2022parameter} smooths candidate scores on a trajectory-distance graph without updating model parameters.
    For autoregressive heads, the unary score is the average conditional log-probability; for diffusion heads, it is computed from executable action chunks.
    KHP are the number of candidate action chunks \((N)\), the graph temperature \((\tau)\), the number of nearest neighbors \((k)\), and the number of smoothing iterations \((T)\).
    \item \textbf{Tent-style}~\cite{wang2020tent} updates the trainable action head using a single sampled action chunk from the current test input.
    For autoregressive heads, we optimize constrained action-token likelihood; for diffusion heads, we optimize the cached velocity-matching loss.
    KHP are the learning rate \((\eta)\), the gradient-clipping threshold \((\delta_{\max})\), and the loss clipping threshold \((\epsilon)\).
\end{itemize}

\pgraph{More Discussion on \cref{tab:tta_strategy_comparison}}
\cref{tab:tta_strategy_comparison} further reveals the efficiency--performance trade-off among different test-time strategies.
We analyze the results from two aspects.
$\blacktriangleright$ In terms of runtime, the cost mainly depends on how each method uses test-time samples.
Tent-style is the most efficient baseline, since it updates the action head with only a single sampled action chunk from the current test input (4.49h on DexMG and 1.74h on SimplerEnv-WidowX).
Best-of-\(N\) incurs higher cost because it samples multiple candidate chunks and directly selects the highest-scoring one without policy updates (14.04h on DexMG and 4.43h on SimplerEnv-WidowX).
LAME-style further performs graph-based score smoothing over sampled candidates, leading to the largest baseline runtime on DexMG and SimplerEnv-WidowX (32.74h and 6.93h).
\Ours requires additional computation for physics-grounded candidate evaluation and online A$^2$-GRPO updates, resulting in 16.84h on DexMG and 7.61h on SimplerEnv-WidowX.
$\blacktriangleright$ In terms of average SR, the key factor is whether the test-time signal is physics-grounded and used for policy updates.
Tent-style updates the action head online but relies on prediction confidence rather than physics-grounded action quality, leading to only +1.69 points on DexMG and a 2.08-point drop on SimplerEnv-WidowX.
Best-of-\(N\) uses physics-grounded scores for candidate selection, but without policy updates, and it brings moderate improvements (+6.17 and +3.13 points).
LAME-style smooths candidate scores for selection, but also lacks policy updates, yielding +1.69 points on DexMG while degrading SimplerEnv-WidowX by 3.12 points.
\Ours combines physics-grounded candidate evaluation with online A$^2$-GRPO updates, achieving the best average SR (+9.92 and +11.46 points).
Overall, \Ours has a reasonable runtime compared with selection-based methods, while enabling actual policy refinement.

\subsection{Limitations and Failure Cases}
\label{sec:app_failure_case}

\pgraph{Failure Case} 
We present two representative failure cases of \Ourvla in \cref{fig:failure_case}.
Although physics-grounded process rewards provide dense feedback on spatial alignment, contact relations, and manipulation progress, they cannot fully resolve failures caused by challenging object geometry or unstable interaction dynamics.
In the carrot placement case, \cref{fig:results_carrot} shows that \Ourvla reaches the carrot and makes contact with it, but the grasp remains unstable.
The elongated and irregular object geometry makes the outcome highly sensitive to the exact contact location.
As a result, \Ourvla fails to establish a stable grasp before lifting, and the carrot remains on the table.
The thread insertion failure in \cref{fig:results_insert} arises from a different challenge.
Although \Ourvla brings the thread close to the ring and roughly aligns it with the insertion direction, the arm holding the ring is not completely stationary.
Small residual motion changes the ring pose during insertion, causing the final insertion to fail despite the initial alignment.
These observations highlight remaining limitations in stable grasp establishment and bimanual object holding during contact-rich manipulation.

\pgraph{Limitations}
Although \Ours achieves great improvements across different VLA backbones and benchmarks, it still has several limitations in challenging manipulation scenarios.
As illustrated in \cref{sec:app_failure_case}, the physics-grounded process reward is built from task-relevant physical primitives, but it does not explicitly model fine-grained object shape, making elongated or irregular objects sensitive to contact locations and grasp stability.
Moreover, \Ours derives supervision from interaction outcomes, while the intrinsic stability of the action chunk itself is only indirectly captured, so residual motions may still prevent the manipulated object from settling for subsequent precise actions.
In addition, as discussed in \cref{sec:app_imp_detail}, the performance gains of \Ours come with additional test-time computation, suggesting that more efficient optimization algorithms remain worth exploring.

\end{document}